\documentclass[preprint,3p,times]{elsarticle}
\usepackage[hyphens,spaces,obeyspaces]{url}

\usepackage{flafter}
\usepackage{amsmath,amssymb,amsfonts}
\usepackage{graphicx,color}
\graphicspath{ {./images/} }
\usepackage{textcomp}
\usepackage{xcolor}

\usepackage[hyphens,spaces,obeyspaces]{url}
\usepackage[hidelinks,hyperfootnotes=false]{hyperref}
\usepackage{algorithm}

\usepackage{glossaries-extra} 
\setabbreviationstyle[acronym]{long-short} 
\glsdisablehyper 

\usepackage{subcaption} 
\usepackage{setspace}
\usepackage{listings}
\usepackage{algpseudocode}
\usepackage{longtable}
\usepackage{booktabs}
\usepackage{amssymb}

\journal{Knowledge-based Systems}

\newacronym{ai}{AI}{Artificial Intelligence}
\newacronym{rl}{RL}{Reinforcement Learning}
\newacronym{scm}{SCM}{Structural Causal Model}
\newacronym{mdp}{MDP}{Markov Decision Process}
\newacronym{dcbo}{DCBO}{Dynamic Causal Bayesian Optimisation}
\newacronym{cbo}{CBO}{Causal Bayesian Optimisation}
\newacronym{bo}{BO}{Bayesian Optimisation}
\newacronym{sb3}{SB3}{Stable Baselines 3}
\newacronym{yt}{YT}{YAWNING-TITAN}
\newacronym{ppo}{PPO}{Proximal Policy Optimisation}
\newacronym{sac}{SAC}{Soft Actor Critic}
\newacronym{hvt}{HVT}{High Value Target}
\newacronym{dag}{DAG}{Directed Acyclic Graph}
\newacronym{fnc}{FNC}{Frazer-Nash Consultancy}
\newacronym{ci}{CI}{Causal Inference}
\newacronym{drl}{DRL}{Deep Reinforcement Learning}
\newacronym{cia}{CIA}{Confidentiality, Integrity, and Availability}
\newacronym{marl}{MARL}{Multi-Agent Reinforcement Learning}
\newacronym{hrdo}{HRDO}{High-Risk and Disruptive Options}
\newacronym{arcd}{ARCD}{Autonomous Resilient Cyber Defence}
\newacronym{dstl}{DSTL}{Defence Science and Technology Laboratory}
\newacronym{caics}{CAICS}{CAusal Inference for Cyber Security}
\newacronym{sarsa}{SARSA}{State–Action–Reward–State–Action}
\newacronym{api}{API}{Application Programming Interface}
\newacronym{nn}{NN}{Neural Network}
\newacronym{pa}{PrimAITE} {Primary-level AI Training Environment} 
\newacronym{apt}{APT} {Advanced Persistent Threat}
\newacronym{aws}{AWS} {Amazon Web Services}
\newacronym{cage}{CAGE}{Cyber Autonomy Gym for Experimentation}
\newacronym{cyborg}{CybORG}{Cyber Operations Research Gym}
\newacronym{mbpo}{MBPO}{Model-Based Policy Optimisation}
\newacronym{simple}{SimPLe}{Simulated Policy Learning}

\begin{document}

\begin{frontmatter}



\title{Causally Aware Reinforcement Learning Agents for Autonomous Cyber Defence}


\author[inst1]{Tom Purves}
\ead{t.purves@hotmail.co.uk}

\affiliation[inst1]{organization={Riskaware Ltd.},
            addressline={Whitefriars, Lewins Mead}, 
            city={Bristol},
            postcode={BS12NT}, 
            country={UK}}
            
\author[inst2]{Konstantinos G. Kyriakopoulos\corref{cor1}} \ead{elkk@lboro.ac.uk}
\cortext[cor1]{Corresponding author}
\author[inst1]{Siân~Jenkins}
\ead{sian.jenkins@riskaware.co.uk}
\author[inst3]{Iain~Phillips}
\ead{i.w.phillips@lboro.ac.uk}
\author[inst1]{Tim Dudman}
\ead{tim.dudman@riskaware.co.uk}

\affiliation[inst2]{organization={Wolfson School of Mechanical, Electrical and Manufacturing Engineering},
            addressline={Loughborough University}, 
            city={Loughborough},
            postcode={LE113TU}, 
            country={UK}}

\affiliation[inst3]{organization={Computer Science},
            addressline={Loughborough University}, 
            city={Loughborough},
            postcode={LE113TU}, 
            country={UK}}

\begin{abstract}
\gls{ai} is seen as a disruptive solution to the ever increasing  security threats on network infrastructures. To automate the process of defending networked environments from such threats, approaches such as \gls{rl} have been used to train agents in cyber adversarial games. One primary challenge is how contextual information could be integrated into \gls{rl} models to create agents
which adapt their behaviour to adversarial posture. Two desirable
characteristics identified for such models are that they should
be interpretable and causal. 

To address this challenge, we propose an approach through the integration of a causal rewards
model with a modified \gls{ppo} agent in Meta's MBRL-Lib framework. Our \gls{rl} agents are trained and evaluated against a range of cyber-relevant scenarios in
the Dstl \gls{yt} environment. We have constructed and experimented with two types of reward functions to facilitate the agent's learning process. 
Evaluation metrics include, among others, games won by the defence agent (blue wins), episode length, healthy nodes and isolated nodes.

Results show that, over all scenarios, our causally aware agent 
achieves better performance than causally-blind state-of-the-art benchmarks in
these scenarios for the above evaluation metrics. In particular, with our proposed \gls{hvt} rewards function, which aims not to disrupt \gls{hvt} nodes, the number of isolated nodes is improved by $17$\% and $18$\% against the model-free and \gls{nn} model-based agents across all scenarios. More importantly, the overall performance improvement for the blue wins metric exceeded that of model-free and \gls{nn} model-based agents by $40$\% and $17$\%, respectively, across all scenarios. 
\end{abstract}
\glsresetall


\begin{graphicalabstract}
\includegraphics[width=.9\linewidth]{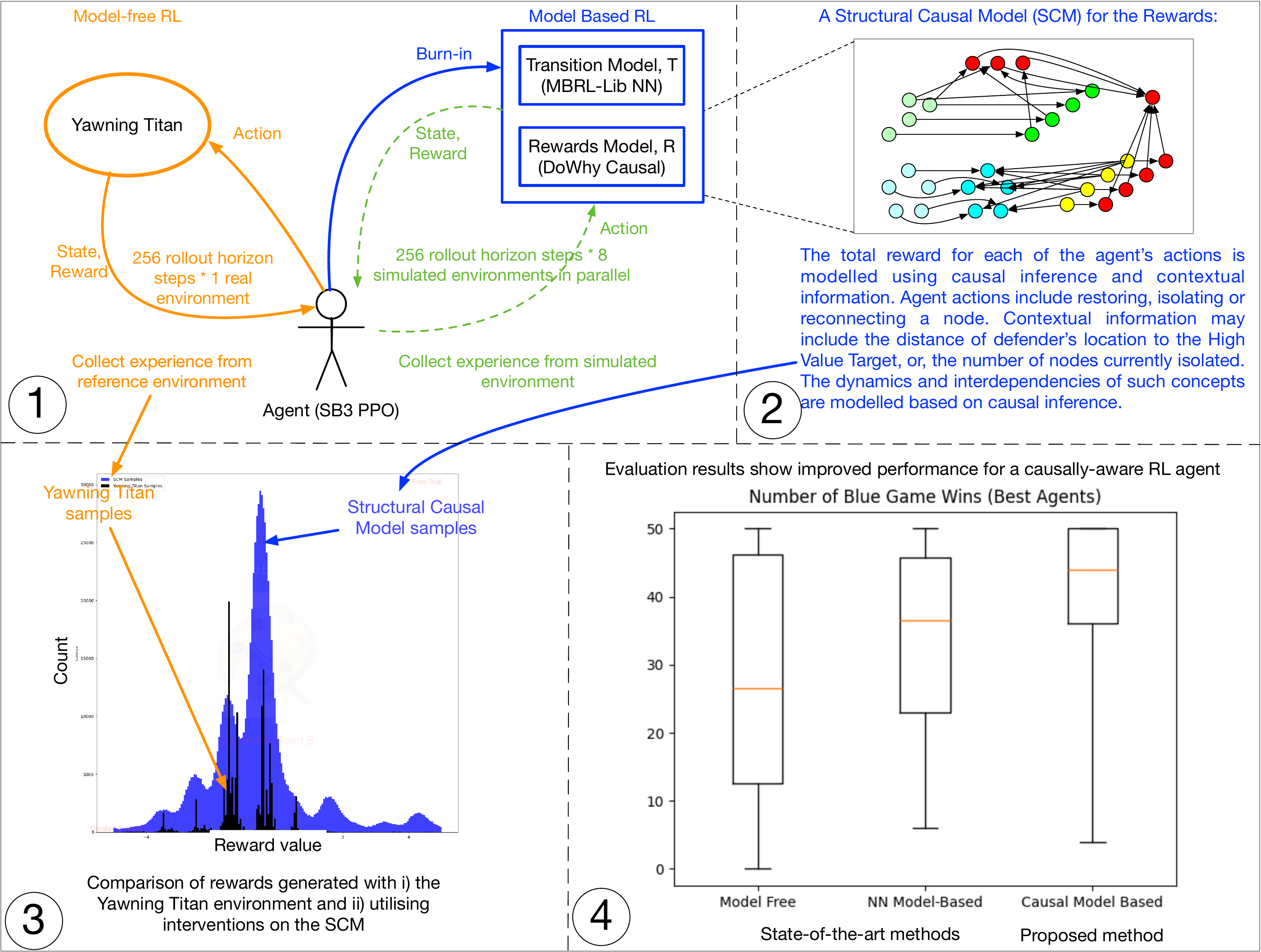}
\end{graphicalabstract}

\begin{highlights}
\item Proposed an approach to integrate causal inference within a Deep Reinforcement Learning (DRL) framework to train agents towards cyber defence automation.
\item Compared the performance of the proposed causally-aware algorithm against a Neural Network, model-based and model-free DRL algorithms.
\item The proposed approach is demonstrated on  PPO agents, but is applicable for any RL algorithm.
\item Results demonstrate an increase in win-rate for the defensive agent by up to $40\%$,  requiring a reduced number of interactions with the environment. 
\end{highlights}


\end{frontmatter}


\section{INTRODUCTION}\label{sec:introduction}
Network security analysts struggle to recognise, prioritise, and
promptly investigate collected evidence of attacks, due to the huge amount of
collected data, false and missed alerts and lack of event semantics \cite{sophoswhitepaper}. Amid the backdrop of a cyber-security arms race, policy makers have recognized \gls{ai} solutions as a driver of both innovation and disruption within the cyber domain~\cite{dhir2021prospective,whitehouse2023cyberstrat,friedmann2023cyberai,nguyen2021deep}.

The behaviour of \gls{rl} agents acting in an adversarial game is an interesting and challenging
problem to analyse. At the core of this stands optimising rewards in a
sequential decision making process, usually modelled by \gls{mdp}. Further challenges include data-inefficient
setups~\cite{zhao2020sim}, safety-critical
environments~\cite{berkenkamp2017safe, zhang2020cautious},
partially-observable~\cite{liu2022partially} or
ill-posed~\cite{noothigattu2019teaching} systems, all of which raise unique
concerns.

Aligning the operation of \gls{rl} with human modes of decision making may
provide inroads towards impactful technologies in regimes where presently,
humans alone are trusted to operate, such as in defence. One hallmark of
cognition is that humans \textit{model} their environments through experience.
Driven by experimental successes~\cite{deisenroth2011pilco, Silver2017,
      kaiser2019model}, a rich literature in modelling using \gls{rl} is evolving at
a high pace. Two desirable characteristics identified for such models are that
they should be interpretable and causal. In the context of causal inference, interpretability is the ability to understand, explain and intuitively capture and communicate the causal dynamics characterising a domain knowledge model \cite{pearl2016causal}. 

State of the art methods for modelling agents interacting with an environment are often pursued in a \gls{rl} paradigm. There are three challenges with current \gls{rl} approaches. Firstly, in large scale deployments, the action space of \gls{rl} agents is tremendously large, which is a problem if action/policy interplay is to be explored effectively \cite{wang2021ordering}. 

Secondly, \gls{rl} agents are generally modelled as a \gls{mdp}. However, the Markov property states that the future state of a system depends only on the present state and action. This implies that the trajectory of all past events and actions is irrelevant to an agent’s current state. This assumption is not valid in many real-world scenarios, where the state-action trajectory provides additional information that is necessary to consider for deploying the optimum action. 

Finally, there is limited work within the intersection of \gls{ci} and threat modelling domains to embed contextual information and provide situational awareness to \gls{rl} defensive agents. \gls{ci}~\cite{neuberg2003causality} is a powerful method for determining actual cause-and-effect
from indirect association. This, and other merits of causal models have been
discussed at length by other authors~\cite{glymour2001mind, sloman2005causal}.

The premise of this work is that domain knowledge can be leveraged as a priori knowledge to help towards modelling the cause-and-effect dynamics of the reward function, which would lead to guiding the \gls{rl} agent in navigating the state and action spaces. At the intersection of \gls{rl} and causal modelling, we produce causal models for networked scenarios and investigate how using these in adversarial settings may aid the training of \gls{rl} agents towards acting optimally to defend a network from hostile or malicious parties.

With a causal model, it is possible, for instance, to estimate how the reward is affected based on the distance from an attacker to a critical asset. There is no such access to a refined cause-and-effect structure in a \gls{nn} model. With a \gls{nn} model, the best one could do is a black-box correlation study across inputs and outputs. 
With a graph like causal structure, the context (i.e. the other variables in the model) is automatically considered. Not only can one ask questions like ‘What is the average reward obtained from reconnecting a critical asset?’, but also ‘What is the average reward obtained from reconnecting a critical asset in the cases where the attacker is nearby’. The intuition here is that if the attacker is close to a critical asset, one would rather try to first eliminate any surrounding attacker before reconnecting it. 

This is the first work to utilise causal graphs that model the reward function of defence \gls{rl} model-based agents trained in a cyber-security setting. As will be discussed in section \ref{sec:scm-graph}, the model-based reward was determined from a causal graph, rather than letting a \gls{nn} emulate it. Taking such an approach replaces the black box nature of a \gls{nn} with a human explainable and intuitive causal model and, furthermore, provides the capability for planning, which is omitted in model-free approaches.

The contribution of this article can be summarised as follows:
\begin{itemize}
    \item Creation of novel causally aware \gls{rl} agents that incorporate the cause-and-effect cyber dynamics, in order to model the rewards within a simulated cyber environment and optimise agent policy. Specifically, by leveraging expert knowledge on how cyber concepts impact each other, e.g. an ``isolation" action increases the number of isolated nodes and relevant costs, we replace the \gls{nn} reward model, improving the agent's policy.
    \item Comparison and evaluation of our proposed \gls{ppo} causally aware model-based agent against two causally-blind agents: a model-free \gls{ppo} agent and a \gls{nn} model-based \gls{ppo} agent. The hypothesis is that a causally aware version of the \gls{ppo} agent would lead to improved behaviour.
    \item Evaluation of two different reward functions to identify additional benefits from agents that are encouraged to avoid isolating or restoring nodes that are of critical nature. In contrast to the standard rewards function, our proposed \gls{hvt} rewards function lead to an improved health of the network, because less \gls{hvt} nodes end up isolated by the end of the simulation game.
    \item Evaluation of the above approaches under a range of cyber scenarios, including low and high skilled adversaries and small and medium sized networks. The skill level concept is used to simulate different levels of threats, from low-skill attackers to \gls{apt} actors.
    \item To evaluate the performance we have used a plethora of evaluation metrics: win rate of agents, mean episode length, proportion of healthy and isolated nodes at the end of a simulated scenario, reward performance and fidelity, training and entropy loss.
\end{itemize}

This article is structured as follows. We discuss related work in Section~\ref{sec:related-work} and cover the preliminary concepts on which we built upon in Section~\ref{sec:approach}.  In Section~\ref{sec:methodology} we outline
our approach to combining \gls{ci} with \gls{rl} for autonomous network
defence. In Section~\ref{sec:results} we analyse the results of training and
evaluation in a range of cyber attack scenarios using two reward functions. In
Section~\ref{sec:conclusion} we conclude, and in Section~\ref{sec:future-work}
we propose directions for future work.

\section{RELATED WORK}
\label{sec:related-work}
Although a rapidly evolving research field, \gls{rl} can be deployed today for
solutions in natural language processing~\cite{sharma2017literature,
      wang2018deep, uc2023survey}, robotics~\cite{lin1991programming,
      kober2013reinforcement, kormushev2013reinforcement} and recommendation
systems~\cite{afsar2022reinforcement, Lin_2023}. \gls{rl} systems have also
been identified as promising research approaches~\cite{foley2022autonomous,
      foley2023inroads} for autonomous network defence agents. Model-based methods~\cite{moerland2023model, luo2022survey} have met success in game
playing~\cite{kaiser2019model} as well as in optimal control tasks in
robotics~\cite{polydoros2017survey} and other real-world problems, where sampling the true environment is
expensive. 

There is also extensive literature on the application of
model-based RL to cyber-security and
cyber-defence~\cite{nguyen2021deep,martinez2019machine}. Specifically, in terms of  \gls{rl} agents towards autonomous defence systems, the authors in \cite{han2018reinforcement} propose Double Deep Q-Networks (DDQN) \cite{vanhasselt2015deepreinforcementlearningdouble} and Asynchronous Advantage Actor-Critic (A3C) \cite{mnih2016asynchronous}  to train agents in selecting optimal actions, such as ``isolate", ``patch", ``reconnect" and ``migrate" network nodes. The ultimate goal of their approach was to protect \gls{hvt} services. To this end, the reward function was informed by whether such services were maintained, shut down or migrated. 
The authors in \cite{han2018reinforcement} further investigate how adversarial \gls{rl} could be used to address poisoning attacks against the defender’s \gls{rl} training process. Such attacks describe situations, where an attacker may alter reward signs or manipulate states to affect the learning process and lead to sub-optimal actions. 

A limitation of such approaches is that they require training with perturbed data instances, in contrast to techniques that quantify the uncertainty of the decision making as an extra degree of insight for inferring that a perturbation attack is undergoing \cite{beechey2023evidential}. Such techniques do not require any training with perturbed datasets or any knowledge that an adversarial attack may take place.
Furthermore, embedding causal inference in the learning process of the agent, which is the focus of our proposed work, is out of scope in \cite{han2018reinforcement}.

In a similar spirit to \cite{han2018reinforcement} and without researching how to embed causal model dynamics in \gls{rl} defensive agents (aka ``blue" agents), the work in \cite{foley2022autonomous} proposes a  hierarchical agent architecture, featuring a controller agent that can defend against two different types of \gls{apt} adversaries.  
The controller is doing this by, firstly, identifying the type of adversary currently attacking the network and then selecting the most appropriate sub-agent to mitigate the specific adversary type. In other words, the hierarchical approach allows the defensive agent to predict the adversary within the early timesteps of an episode, and choose the most appropriate sub-agent to defend against it.
    
Each sub-agent is an \gls{rl} agent itself trained, using an intrinsic reward, i.e. curiosity \cite{pathak2017curiosity}, to defend against a prescriptive and a more general \gls{apt} adversary, respectively, as described in the \gls{cage} Challenge \cite{cage_challenge_announcement}. The advantage of a hierarchical approach is that it provides a more generalised performance  than the individual sub-agents, i.e. it has higher performance when the underlying adversarial type is unknown, which is usually the case. The work was implemented in the \gls{cyborg} \cite{cyborg} environment. 

The work in \cite{foley2023inroads} is an extension of \cite{foley2022autonomous}, focusing on the internal design of the sub-agents. 
The presented work demonstrates two new types of controllers, one heuristic and another bandit-based learning algorithm, to coordinate selection of which defensive sub-agent will deploy an action based on the sequence of observations they receive. 
Regarding the defence sub-agent \gls{nn} structure, the authors have introduced two variations for the prescriptive \gls{apt} adversary by appending the observation with a single bit to indicate the success of the previously deployed action.

In contrast to the above works, our approach aims to extend the traditional Deep \gls{rl} model-based approach by incorporating a
causal representation of the factors contributing to the agent's reward. Our hypothesis is that using expert knowledge to model the reward dynamics will provide an advantage for the agent to navigate  the cybersecurity \gls{rl} environment, simulated in Dstl’s \gls{yt} \cite{yt}. Our work is inspired by the recent evidence that
the \gls{dcbo} algorithm \cite{aglietti2021dynamic}, which is outside the remit of RL paradigms, permits optimal control of cyber-defence agents. \gls{dcbo} is a dynamic extension to \gls{cbo}, whereby the causal effects are evolving over time.

The authors in \cite{yawningtitan} have demonstrated how to provide optimal action recommendations to a BA within \gls{yt} \cite{yt}. Three algorithms for decision making have been evaluated: \gls{bo}, \gls{cbo}, \gls{dcbo}. \gls{cbo} and \gls{dcbo}, due to their embedded causal relationships, converged faster in respect to the conventional \gls{bo}. However, the temporal relationships did not offer any benefit towards convergence on the optimal solution. One of the assumptions by the authors is the absence of unmeasured confounders, i.e. variables that are associated with both the treatment and the outcome variables. 

Regarding simulation environments, there are several options, such as \gls{yt} \cite{yt}, \gls{pa} \cite{pa}, CybORG \cite{cyborg}, CyGIL \cite{cygil}, FARLAND \cite{farland}, CyberBattleSim \cite{mssim} and NetSecGame \cite{rigaki2023out}. 
We will focus on two environments: CybORG and \gls{yt}. 

CybORG is a \gls{marl} simulated environment for developing \gls{rl} agents to address cyber security challenges. It supports a defender and an adversary agent, who interact with the turn-based environment using the actions available to them. Noteworthy, CybORG also supports network emulation on top of \gls{aws} infrastructure, in order to bridge the performance divergence between simulations and reality. This is achieved by carefully designed overlapping actions among the various agents and their impact on the environment.

On the other hand, \gls{yt} is an abstract, graph-based
cyber-security simulation environment, where defensive autonomous agents face
off against probabilistic red agents. It is therefore an ideal testbed for our
prototype algorithm. \gls{yt} follows the Gymnasium \gls{api}~\cite{towers_gymnasium_2023}, which permits
communication between learning algorithms and environments. A wealth of
literature is available on \gls{yt} and its use in an applied cyber-security
research
testbed~\cite{foley2023inroads,vyas2023automated,nyberg2023training,collyer2022acd}.

\section{PRELIMINARIES}\label{sec:approach}

\subsection{Reinforcement Learning}

\gls{rl}~\cite{sutton2018reinforcement} is one of the
three major paradigms of machine learning, along with supervised and
unsupervised machine learning. \gls{rl} involves
maximising the future rewards received by an agent from an environment, which
is often modelled as a \gls{mdp}~\cite{sutton2018reinforcement}. \gls{drl} has come to be synonymous with the
application of \gls{nn} approaches to approximate the plethora of functions present
in \gls{rl}-solvable problems. The generalisability of neural
networks as approximators for producing agents which are able to learn principles of
optimal control without explicit reference to state action pairs makes them particularly suitable.

We take as our \gls{mdp} the 4-tuple $(S,A,P_{a},R)$, with $S$ being a
constant state space, $A$ being an action space, $P_{a}(s,s') = \Pr(s'|s,a)$
the probability that action $a$ in state $s$ results in a new environment state $s'$, and
$R$ denoting the rewards issued to the agent from the environment under state transition from $s$ to $s'$, when the action taken is $a$. The underlying \gls{rl}
paradigm of interest is a problem of maximising the expectation $E\left[
        \sum_{t=0}^{\infty} \gamma^{t} R\right]$ with discount factor $\gamma \in
    (0,1)$ that reduces the influence of future rewards and is governed by the Bellman equation for the value function with
optimal policy $V^{*}$:

\begin{equation}
    V^{*}(s) = \max_{a}\Big(R + \gamma V(T(s,a))\Big)\\
\end{equation}

where $T$ is the associated transition operator for the MDP in question. 
While this traditional approach governs the \textit{infinite horizon}
MDP, similar methods are applicable to \textit{finite horizon}
environments, such as the cyber attack scenarios we construct.

Of particular interest to this work are \textit{model-based} \gls{rl}
algorithms. The \gls{mdp} modelling the environment
is observed by a \gls{rl} agent. This \gls{mdp}, characterized by the
transition function $T$ and reward function $R$, is \textit{learned} by the
agent. The learned model then serves as a sample generator, permitting the
agent to \textit{imagine} experiences that \textit{may never actually occur}.
This is analogous to human cognition, where `the image of the world around us,
which we carry in our head, is just a model' \cite{forrester1971counterintuitive}, the \gls{rl}
agent is able to learn from experiences created in its own internal model.

\subsection{Causal Analysis}
Cause and effect have recently been given a precise framework though the work
of Pearl~\cite{hernan2010causal}. A symbiosis between nonparametric structural
equations and a graphical approach is achieved through the
\textit{do-calculus}. Traditional statistical analysis\footnote{Consider
    regression, estimation, and hypothesis testing techniques to illustrate what is
    meant by `statistical analysis'.} is geared to assess parameters of a
distribution from samples drawn from that distribution. Using this, one can
infer associations among variables, or the future likelihood of events based on
past occurrence. Causal analysis goes beyond this regime as it enables a
researcher to deliberately take an action to change the value of a variable of
interest\footnote{This is known as an intervention or treatment in terms of
    causal analysis.}. In other words, causal analysis investigates the impact of
changing conditions, i.e. application of external interventions, to a system.
Therefore, the phrase \textit{``correlation does not imply causation"} is
concretised into a useful principle.

Given that causal analysis is a proper and consistent science of intervention
and observation, it seems natural that causal concepts would find ready
application in model-based \gls{rl}. Stated briefly, models of one's agency
require a special kind of inference. Causal models make statements of the
form \textit{cum hoc ergo propter hoc} (`with this, therefore because of
this'). 

The proposed approach suggests that since an agent may incorporate a model that reflects the environment (as the agent perceives it), such a model could be causal. Thus, an agent would be
able to distinguish the dynamical system it is modelling, and its own place within that system.
In addition, an interpretable modeling approach would enable practitioners to derive insights and communicate to peers or non-experts the underlying mechanisms that govern the model's dynamics. The latter would enable peers to further critique and validate the model \cite{pearl2016causal}. To this end, a \gls{scm} is used as a model for the rewards $R$ in our
scenario and employ this in our model-based \gls{rl} system. By explicitly modelling the causal dynamics among variables, \gls{scm}s make the underlying assumptions of causal relationships clear and transparent \cite{neuberg2003causality}.

\section{METHODOLOGY}\label{sec:methodology}
\subsection{Causal Inference driven PPO Algorithm}
\label{sec:algorithm}
This section discusses the approach used to integrate model-based RL and causal modelling in the context of autonomous network defence.

 Specifically, our causally aware algorithm, titled \gls{caics}, is inspired in part by the work in~\cite{kaiser2019model}, and in part by \gls{dcbo}~\cite{yawningtitan}.

\begin{figure}[tb]
    \centering
    \includegraphics[width=.5\linewidth]{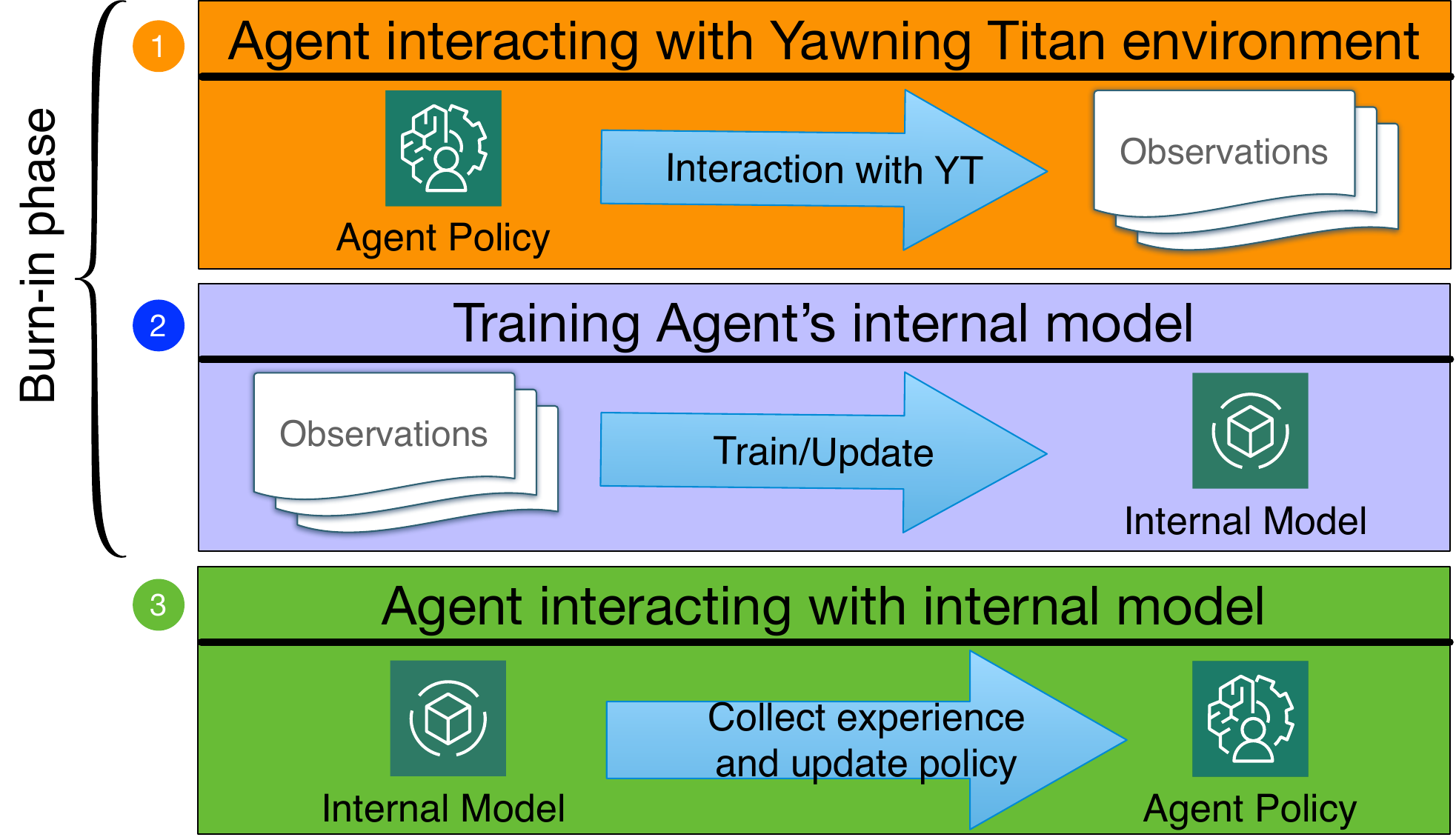}
    \caption{An overview of the mode-based approach with the three stages, as described in the \gls{simple} approach (adapted from \cite{kaiser2019model}). The three stages are conceptually linked with the enumerated arrows in our proposed \gls{caics} algorithm and workflow, as presented in Fig. \ref{fig:algo} and \ref{fig:workflow}, respectively.}
    \label{fig:simple}
\end{figure}

Our proposed causally-aware agent design is based on the model-based approach depicted in Fig. \ref{fig:simple}, as proposed in the \gls{simple} algorithm~\cite{kaiser2019model}. In the \gls{simple} approach, there are three steps:

\begin{enumerate}
    \item The \gls{rl} agent interacts with the \gls{yt} environment following the most current policy (the policy is initialised randomly).
    \item All obtained observations are used to train/update the agent's internal model.
    \item The \gls{rl} agent updates its policy by interacting with the internal model. The newly updated policy will be used to i) evaluate the performance of the agent and ii) collect more observations (i.e. back to step 
    \#1). 
\end{enumerate}

\begin{figure}[tb]
    \centering
    \includegraphics[width=.5\linewidth]{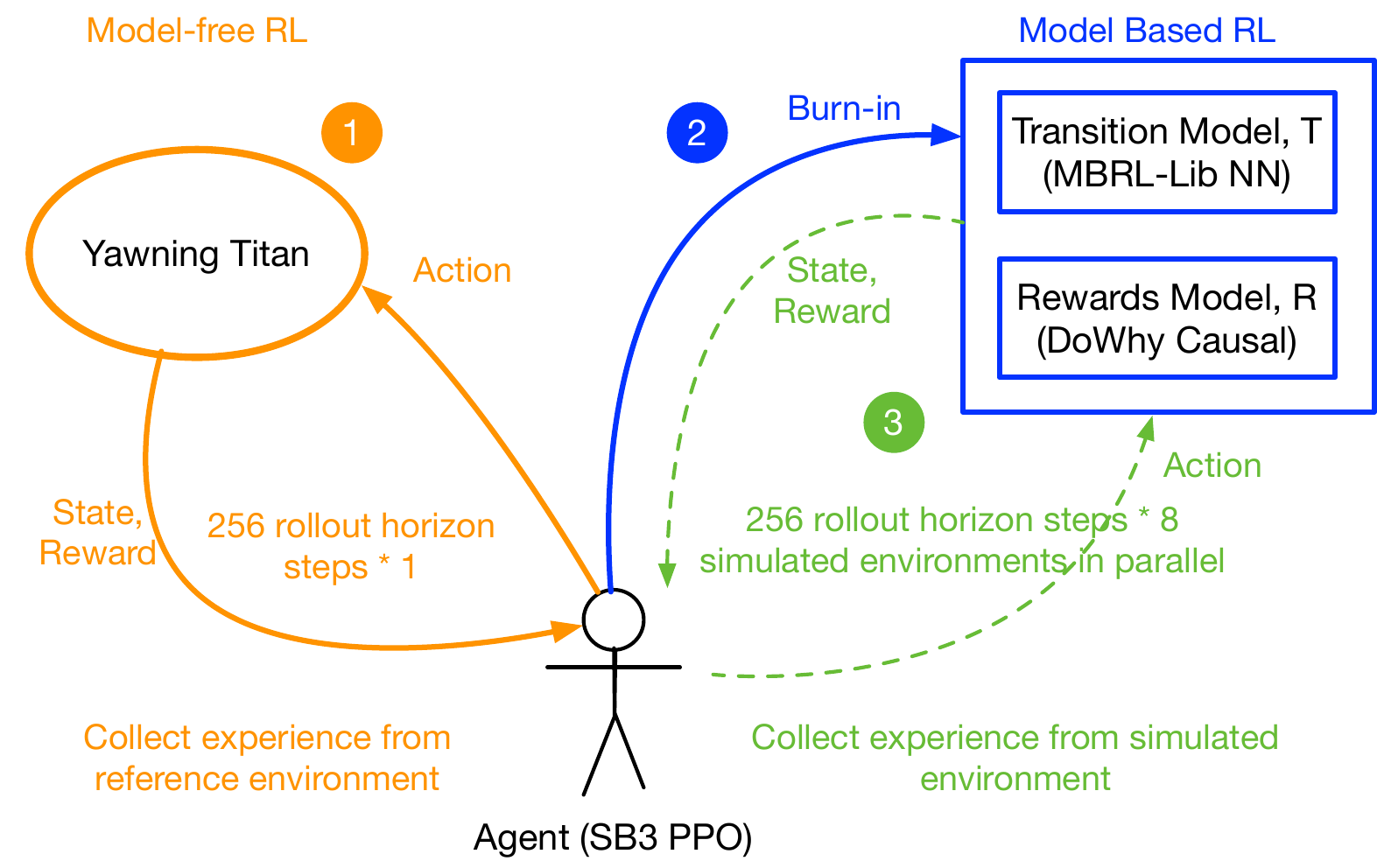}
    \caption{Our algorithmic approach based on the Dyna framework \cite{10.1145/122344.122377} and the \gls{simple} approach \cite{kaiser2019model}. The numbers link the algorithmic approach to the \gls{simple} model-based approach (Fig. \ref{fig:simple}) and the proposed workflow (Fig. \ref{fig:workflow}). Models of the 8 simulated environments are fitted to data collected during beginning of the simulation, which we refer as the ``burn-in" phase. Each model (T, R) is populated via the variables shown under burn-in phase, in Fig. \ref{fig:workflow}.}
    \label{fig:algo}
\end{figure}

Fig. \ref{fig:algo}, depicts how the proposed, causally aware, agent collects experiences. As depicted, samples are generated from agent interactions with \gls{yt}, the reference environment (left-hand side in Fig. \ref{fig:algo}) $env$, and the simulated environment (right-hand side) through the transition, $T$, and reward, $R$, models. Across each rollout \footnote{In \gls{rl}, a ``rollout" is the process of running a policy in the environment to generate a trajectory of states, actions, rewards, and next states.}, we use multiple, $sim_{num}$, modelled trajectories in tandem with a single reference environment trajectory. In our experiments, $sim_{num}$ was set to $8$ and the rollout horizon, $n_{steps}$, was set to $256$\footnote{The rollout horizon is a hyperparameter that determines the length of the rollout or the number of steps that the agent takes during each simulation. The length of the rollout horizon can have a significant impact on the performance and convergence of the reinforcement learning algorithm.}.

In ``traditional" \gls{rl}, the reward is obtained by playing a game in the environment. However, we may not have unlimited access to the environment and playing the game may take a ``long" training time in terms of interaction steps with the environment. In contrast, the model-based advantage of sampling the simulated environment leads to less sampling of the reference environment during training at the expense of more computation, but it also allows the agent to learn from the introduced causally-aware reward model. Furthermore, an agent having access to a model enables it to estimate how a hypothetical action may affect the outcome, before the agent actually takes that action.

Recall that the essential
ingredients for a model-based \gls{rl} algorithm are some notion of a
transition model $T:S \times A \rightarrow S$, which is a probabilistic mapping from
one state to the next, and a rewards model $R:S \times A \rightarrow
    \mathbb{R}$. Together, $(T, R)$, allow the agent to simulate the true
\gls{mdp} environment, $env$.

\begin{figure}[htb]
    \centering
    \includegraphics[width=0.5\linewidth]{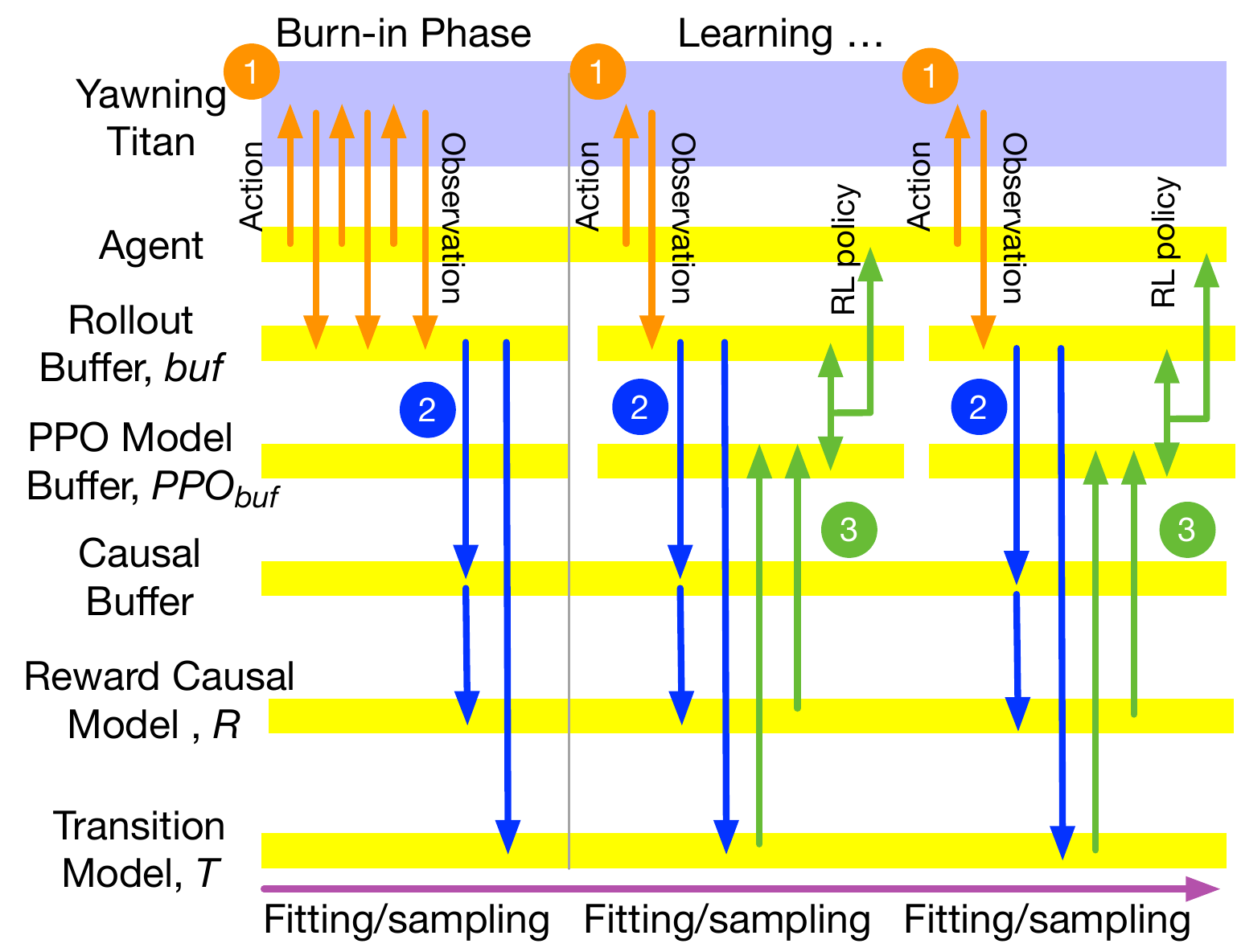}
    \caption{Workflow showing how the algorithmic variables are populated. The numbers link the proposed workflow to the algorithmic approach (Fig. \ref{fig:algo}) and the \gls{simple} model-based approach (Fig. \ref{fig:simple}). The agent takes actions in the reference environment ($env$). The results of this experience are stored in the rollout buffer, $buf$ (\#1), and used to fit a reward model (\#2) which, in turn, is used to generate additional training samples (\#3). The \gls{rl} policy is updated with the rewards obtained from both the reference (\gls{yt}) and simulated (modeled) environments (\#3), as seen in lines 6, 9 and 12 in Algorithm \ref{algo:onpolicy}.}
    \label{fig:workflow}
\end{figure}

In~\cite{kaiser2019model}, the rewards model is learned with a \gls{nn}, along with the transition model. We make use of a rollout buffer, aka as a \gls{sarsa} buffer,
$buf$, in order to store these transitions. However, instead of relying on a
\gls{nn} to fit our rewards model $R$, our approach is to model the rewards model
$R$ with an \gls{scm}. Fig. \ref{fig:workflow} shows the workflow for populating the various buffers and models, their relation to each other and to the environment. 

We outline the on-policy version of our algorithm in
Algorithm~\ref{algo:onpolicy}. The policy
and value functions of the \gls{ppo} agent $PPO_{\pi}$ are updated (line 12) making use of a \gls{sb3} \gls{ppo} buffer, $PPO_{buf}$, and the samples from the reference and simulated environments, as shown on lines 6 and 9, respectively. The agent in
    Algorithm~\ref{algo:onpolicy} is fundamentally agnostic to the source of data
samples. The size of the $PPO_{buf}$ is a hyperparameter for the problem.

\begin{algorithm}[b]
    \caption{On-policy model based \gls{rl} with causal inference}
    \label{algo:onpolicy}
    \begin{algorithmic}[1]
        \Require$PPO_{\pi}$, $PPO_{buf}$, $env$, $buf$, $sim_{num}$
        \While{$init$}
        \State$buf \gets env$  \Comment{Burn-in phase.}
        \EndWhile
        \State $T,R \gets buf$ \Comment{Initial fitting.}
        \While{$\textbf{not }done$}
        \State$PPO_{buf} \gets PPO_{buf} \cup GET(env, PPO_{\pi}) $ \\ \Comment{Get experience from reference env.}
        \For{$i \in sim_{num}$}
        \State$PPO_{buf} \gets PPO_{buf} \cup GET((T,R), PPO_{\pi}) $ \\ \Comment{Get simulated experience.}
        \EndFor
        \State $PPO_{\pi} \gets TRAIN(PPO_{buf})$ \Comment{Train \gls{rl}.}
        \EndWhile
    \end{algorithmic}
\end{algorithm}

We also experimented with an off-policy approach, using a \gls{sac} agent. The off-policy case is
    a simple alteration, where $PPO_{\pi}$ is replaced with $SAC_{\pi}$, and the
    $PPO_{buf}$ is combined with the SARSA buffer
    $buf$. This off-policy algorithm is closely analogous to the \gls{mbpo}
    algorithm~\cite{janner2021trust}, included in the MBRL-Lib framework. 
    However, even though the \gls{sac} agent can handle both discrete and continuous observation spaces, its use is more appropriate for continuous action spaces. Thus, because the action space of
    the chosen environment (see Section \ref{sec:cybersecscenario}) is discrete, the \gls{sac} agent underperformed in comparison to the PPO agent and, therefore, we do not include any off-policy results in this article. \gls{ppo} natively accepts discrete/multidiscrete action spaces, congenial for \gls{rl} in discrete environments, whereby \gls{sac} does not.

\subsection{Simulated Cyber Security Environment}\label{sec:cybersecscenario}
In order for our agent to interact with a cyber-security relevant environment, we turn to
\gls{yt}~\cite{yt}. \gls{yt} is highly configurable, and a particular
configuration will hereafter be referred to as a \textit{scenario}. In \gls{yt} there are two agents present; these are an adversary (red) agent, with configured skill
level $RS$ forming part of the scenario (as described in Section \ref{sec:scenarios}) and a defending (blue)  agent. 

A graph comprised of individual nodes $n$ represents networked devices, which
are either compromised or not compromised. The nodes have a randomly assigned
vulnerability score $vuln(n)$. Connections between devices are represented as
edges in the graph. The scenario is turn-based, and the order of execution is
as follows:

\begin{enumerate}
    \item The red agent performs a turn.
    \item The simulator checks if the red agent has won.
    \item The blue agent performs a turn.
    \item The environment rewards the blue agent.
\end{enumerate}

The red turn is probabilistic, meaning the actions of the red
agent are modelled without a particular \gls{rl} policy or strategy. At each turn, the
red agent attacks from a compromised node to an uncompromised node\footnote{In
    this scenario, the attack surface~\cite{manadhata2004measuring} is the set of
    nodes which are less than a single hop in the graph from any currently
    compromised node.} which, if successful, it immediately moves to and
compromises. Attacks are deemed successful when the attack score exceeds a randomly generated integer between $0$ and $100$, as described by:

\begin{equation}
\label{eq:attac_score}
RS^2 / \Big(RS +
    (1-vuln(n))\Big) \geq u \sim \mathcal{U}(0,1)
\end{equation}

The attack score provides a probabilistic model of real-world attack scenarios, where the probability of success is determined not only by the red agent's skill ($RS$ as seen in the denominator of eq. \ref{eq:attac_score}), but also by the target node's defences ($1 - vuln(n)$). The numerator is the square of the red agent's skill level, in order to emphasise it's impact. By squaring the skill level and taking the defence into consideration, the formula simulates a non-linear interaction between these factors, reflecting the complexity of cyber defence mechanisms \cite{yt}. 

If uninterrupted by the blue
agent, the red agent compromise spreads through the network. There also exist
nodes marked as `entry points' to the network, which can be attacked by the red
agent at any point in the simulation, irrespective of any compromised status.

At each blue turn, the blue agent receives an observation of state $s$ from the
environment, and decides on an action $a$. The action $a$ is picked from the
set $\{ReconN, IsoN, RestN, ReduV\}$, which respectively denotes the reconnect
node (which reconnects a device to the network, emulating removing blanket
firewalls or power-up), isolate node (which simulates applying blanket firewalls
or power-down), restore node (which simulates a reset of the device to a backup
state), and reduce vulnerability (which simulates enhancement of security
controls on the device, such as updating old software to patch vulnerabilities)
actions respectively. 

Encoded within state $s$ are quantities concerning the health of
the network, flags signifying compromise, the current adjacency matrix for the
network, flags denoting particularly important devices on that network (e.g. the
\gls{hvt} and the entry points to the network), as well as the node
vulnerability score.

The game is won by the red agent if the compromise spreads to a \gls{hvt}. We
define the blue agent as the winner when the simulation length exceeds
an upper bound on steps, arbitrarily set here to be $500$.

\subsection{Reward functions}
\label{ssec:rf}
We have constructed and experimented with two types of reward functions to facilitate the learning
process. A standard reward function and a modified one that provides the blue agent with additional context about the type of node on which it deployed an action. i.e. whether the node is a \gls{hvt} or not.

\subsubsection{Standard reward function}
The standard reward function is the weighted sum of the number of nodes compromised/isolated and the \emph{change} in number of nodes compromised/isolated. The former, represents the health of the network and the latter indicates whether the last action deteriorated or improved the health of the network. In other words, the standard reward function for step $t$ is defined as:

\begin{align}
    \label{eq:rewards}
    R = \sum_{n=0}^{N} & \biggl( \alpha_{iso}\mathcal{I}^{iso}_{t}(n) + \beta_{iso} \bigl(\mathcal{I}^{iso}_{t}(n) - \mathcal{I}^{iso}_{t-1}(n)\bigr) \nonumber
                     \\  & + \alpha_{comp}\mathcal{I}^{comp}_{t}(n)
    + \beta_{comp} \bigl(\mathcal{I}^{comp}_{t}(n) \nonumber \\ & - \mathcal{I}^{comp}_{t-1}(n)\bigr) \biggr)+ C_{t} + R^{TERM}_{t},
\end{align}

where $\mathcal{I}^{iso}_{t}(n)$ is the indicator function over the isolation
status of nodes ($\mathcal{I}^{iso}$ returns $1$ \textit{iff} evaluated on an
isolated node and a $0$ otherwise) at time $t$, $\mathcal{I}^{comp}_{t}(n)$ is
the indicator function over compromised status of nodes at time $t$, with
$(t-1)$ terms representing indicator functions for compromise and isolation
status at time step $t-1$. Therefore, $\sum_{n}\mathcal{I}^{iso}_{t}(n)$
represents the number of isolated network nodes at time $t$, and similarly for
compromise. The term 

\begin{equation}
C_{t} = C^{ReconN}_{t}+ C^{IsoN}_{t} \nonumber+
    C^{RestN}_{t}+ C^{ReduV}_{t}
\end{equation}
represents an inherent cost applied for
performing one of the four actions. $R^{TERM}_{t}$ represents the rewards
issued for blue winning or losing the game, fixed at $+1000$ and $-1000$
respectively. The coefficients $\alpha_{iso}, \alpha_{comp}$ represent costs
for nodes that are already isolated or compromised (i.e costs associated with the current health of the network),  respectively. Similarly,
the coefficients $\beta_{iso}, \beta_{comp}$ represent costs for nodes \textit{becoming}
isolated or compromised after an action is taken\footnote{Note that this number is distinct from the raw
    cost associated with the $IsoN$ action. It is possible to isolate a different
    number of nodes by application of $IsoN$ action. The number of nodes that
    actually get isolated depends upon network topology. A similar illustration
    works for compromised nodes, application of $RestN$ to an uncompromised node
    will not result in a change in the compromised status of the network but does
    still cost the agent to implement.}, respectively. 
    
    We set $\alpha_{iso} = 0.025$, $\alpha_{comp} = 0.025$, $\beta_{iso}=1$, $\beta_{comp}=2$, which reflects the
physical intuition that becoming compromised is twice as `bad' as becoming
isolated. But once isolated/compromised, a node deviating from the ideal
operating circumstance in any way results in equally harsh penalties issued to
the agent. These coefficients are simplistic assumptions, but provide a
suitable level of richness to the rewards that allows the construction of a
representative causal model for our research.

The $\alpha$ and $\beta$ parameters, along with the action costs are defined within the $reward\_functions.py$ file in \gls{yt}:

\begin{lstlisting}
# Raw cost for performing actions
action_cost = {
"reduce_vulnerability": 0,
"restore_node": 1,
"isolate": 1,
"connect": 0,

# Costs associated with leaving nodes compromised or isolated
state_based_costs = {
"per_node_compromised_cost": 0.025,
"per_node_isolated_cost": 0.025

# Costs associated with a change in state
transition_based_costs = {
"node_connection_change_cost": 1,
"node_compromised_change_cost": 2
}
\end{lstlisting}

\subsubsection{\gls{hvt} reward function}
\label{ssec:hvt}
The
intuition behind designing this reward function is that we would like to train agents that avoid isolating or
restoring \gls{hvt} nodes, since, in real applications, tampering with an
\gls{hvt} node would have a higher \gls{cia} impact on the mission function
provided by the network.

Thus, if the action is applied on an \gls{hvt} node, the respective restoration
and isolation costs are \emph{doubled} in comparison to the costs of the standard reward
function. Notably, this cost alteration for the \gls{hvt}
reward function did not require any modification to the SCM because all
relevant concepts, such as the distance between the location of the node where
the action was applied and the \gls{hvt}, were already included in the SCM (as will be detailed in Section \ref{sec:scm-graph}). The following code was part of the \gls{hvt} reward function implementation:

\begin{lstlisting}
important_nodes = network_interface.get_high_value_nodes()
cost = action_cost[blue_action]
if blue_node in important_nodes:
    cost *= 2
\end{lstlisting}

\subsection{Cyber Security Scenarios}
\label{sec:scenarios}
Four distinct scenarios have been constructed for evaluation of our agent.
These are:
\begin{itemize}
    \item Low skill adversary, small network
    \item High skill adversary, small network
    \item Low skill adversary, medium network
    \item High skill adversary, medium network
\end{itemize}

The red skill, $RS$, concept is used to model different levels of threats, which helps in simulating a variety of scenarios in cybersecurity training and testing within \gls{yt}. The higher the $RS$ level the more likely for the attack to succeed \cite{yt}. The $RS$ levels are set in the $game\_modes$ configuration file within the \gls{yt} file structure, with the low skill adversary acting with both a low skill level, $RS=0.33$, and selecting a random node (from all possible targets) as a target at each turn. The high skill level adversary has a higher configured skill level, $RS=0.67$, and selects the most vulnerable node as a target at each turn. These configurations attempt to simulate different levels of threats, from low-skill attackers to \gls{apt}s. 

The number of nodes is arbitrarily set to $18$ and $25$ for the small and medium networks, respectively, based on the provided \gls{yt} examples \cite{yt}, and aiming to compare two network sizes, one nearly $50$\% larger from the other. The focus is on the algorithmic performance difference between these network sizes, as will be discussed in section \ref{sec:results}, rather than on the absolute number of nodes. 

\subsection{Causal model design}
\label{sec:scm-graph}
\begin{figure*}[t]
    \centering
    \includegraphics[width=\linewidth]{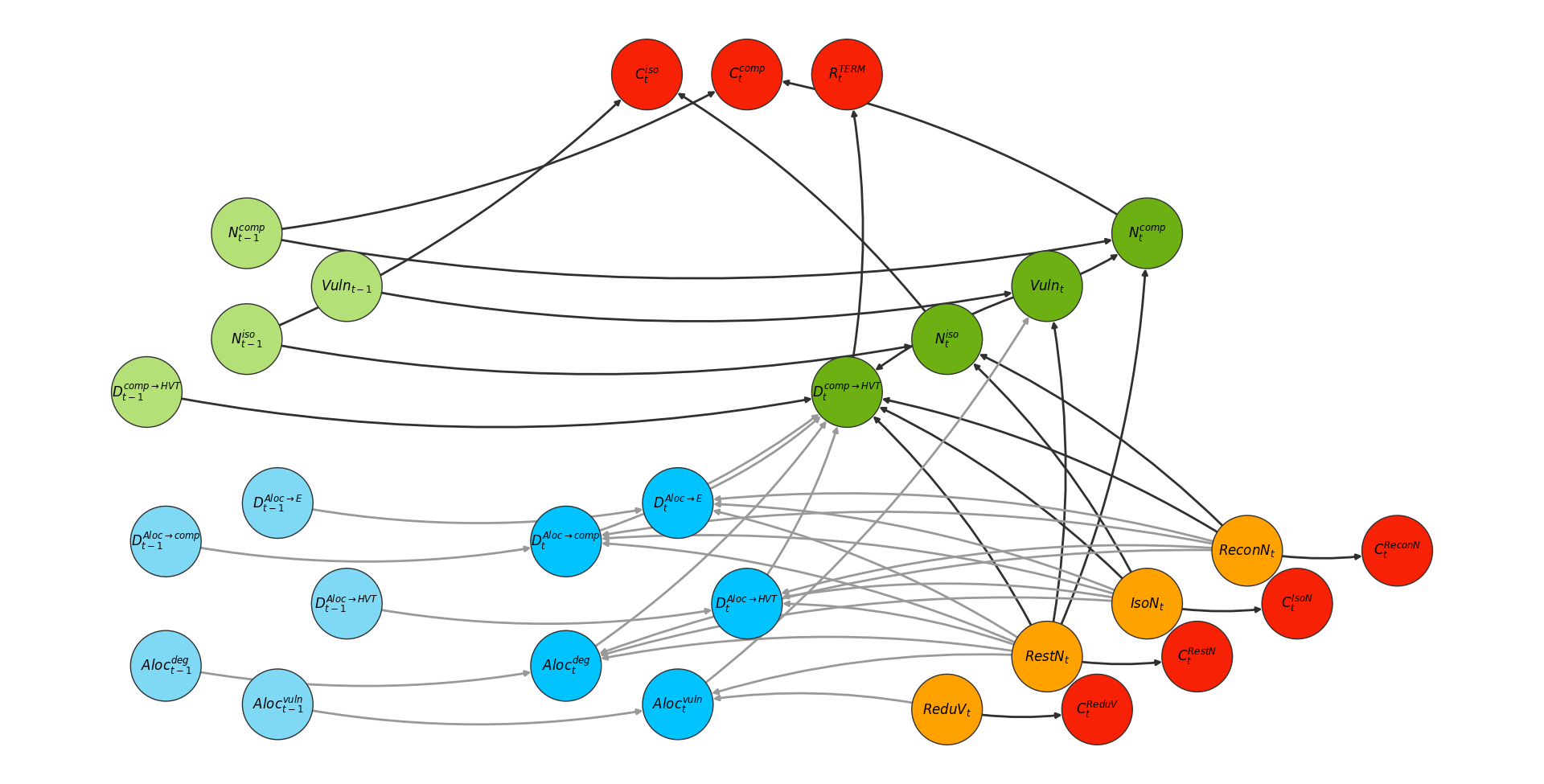}
    \caption{The \glsxtrshort{scm} used to model rewards in all scenarios.
    Grey lines and black lines have no special significance other than
    to aid visual clarity. Blue nodes represent variables concerned with action-locations. The green nodes are variables that consider network state. The orange nodes represent variables which can have interventions performed upon them. The red nodes represent costs and are summed to give total rewards. Lighter colours indicate variables that represent network dynamics on their darker coloured twins. The target variable is the Total reward at time $t$,  $R^{tot}_{t}$ (not shown above), which is composed of all the relevant costs.}
    \label{fig:scm}
\end{figure*}

In this section we
discuss the causal model we have constructed to describe the connections between
equation~\eqref{eq:rewards} and state as observed (and modelled internally) by
our agent. The \gls{dag} we consider is depicted in Fig.~\ref{fig:scm}. We
note that our \gls{scm} is dynamical in nature, i.e. the \gls{scm} depends on variables \textit{just before} and \textit{just
        after} an intervention takes place.

This model serves to represent dependencies between variables that can be
measured in state $s$. The agent is able to use \gls{sarsa}
type~\cite{sutton2018reinforcement} transition buffers to fit this causal model
on the data that it obtains during training (as depicted in Fig. \ref{fig:workflow}). 

The arrows in the causal model are
modelled with regressors, random-forests or empirical distribution fit provided by
scikit-learn~\cite{scikitlearn}. These three approaches were used to train the causal model with the respective dependencies of the fit, i.e. the independent variables used in the algorithm, given by the connections in the \gls{dag} shown in Fig. \ref{fig:scm}. Root nodes in the \gls{dag} are characterized by empirical distributions in the \gls{scm}. Linear regressions were chosen when the underlying function to be learned is indeed linear. Random forests cover the complicated dependencies and are chosen for their excellent speed and performance record.

The causal graph was designed by identifying concepts within the \gls{yt} environment that would contribute to the reward obtained after the blue agent deploys an action. The causal graph essentially captures how the reward value would behave by considering which action is deployed, on which network node this action is applied and other situational awareness related concepts. Specifically, the causal graph is composed of the following concepts:

Situational awareness concepts about network status (green nodes) fit empirically:\\
\\
\begin{tabular}{l|p{7cm}}
$N^{comp}_{t-1}$ & Number of nodes compromised at $t-1$\\
$Vuln_{t-1}$ & Vulnerability in network at $t-1$\\
$N^{iso}_{t-1}$ & Number of nodes isolated at $t-1$\\
$D^{comp \rightarrow HVT}_{t-1}$ & Red to HVT distance at $t-1$\\
\end{tabular}
\\

Concepts related to action location (blue nodes) fit empirically:\\
\\
\begin{tabular}{l|p{7cm}}
$D^{Aloc \rightarrow HVT}_{t-1}$ & Distance from action location to HVT at $t-1$\\
$D^{Aloc \rightarrow E}_{t-1}$ & Distance from action location to entry point at $t-1$\\
$D^{Aloc \rightarrow comp}_{t-1}$ & Distance from action location to Red Agent at $t-1$\\
$Aloc^{deg}_{t-1}$ & Action location degree at $t-1$\\
$Aloc^{vuln}_{t-1}$ & Action location vulnerability at $t-1$\\
\end{tabular}\\

The same concepts as above are repeated for time instance $t$ and fit with random forest except for $Vuln_{t}$ and $Aloc^{vuln}_{t}$ which are fit using linear regression.

Type of actions (orange nodes) fit empirically:\\

\begin{tabular}{l|p{7cm}}
$\mathit{ReduV_{T}}$ & Reduce vulnerability action\\
$\mathit{RestN_{T}}$ & Restore node action\\
$\mathit{IsoN_{T}}$ & Isolate node action\\
$\mathit{ReconN_{T}}$ & Reconnect node action\\
\end{tabular}\\

Costs of actions (red nodes, bottom right in Fig. \ref{fig:scm}), fit with linear regression:\\

\begin{tabular}{l|p{7cm}}
$C^{ReduV}_{T}$ & Cost for reducing vulnerability\\
$C^{RestN}_{T}$ & Cost for restore action\\
$C^{IsoN}_{T}$ & Cost for isolate action\\
$C^{ReconN}_{T}$ & Cost for reconnect action\\
\end{tabular}\\

Costs due to network status (red nodes, top in Fig. \ref{fig:scm}), fit with linear regression:\\
\begin{tabular}{l|p{7cm}}
$\mathit{C^{iso}_{T}}$ & Cost for isolated nodes\\
$\mathit{C^{comp}_{T}}$ & Cost for compromised nodes\\
$\mathit{R^{TERM}_{T}}$ & Termination cost, when loosing or winning an episode\\
$\mathit{R^{tot}_{T}}$ & Total rewards at time T.\\
\end{tabular}\\

The causal inference tasks, in
particular, drawing intervention samples from the fitted \gls{scm}, are
conducted in the Microsoft DoWhy~\cite{dowhy} framework. Note that any
computational speed implications due to this library are only present during
training and consequently do not impact evaluation. 

\subsection{Libraries and hardware}
\label{subsec:Libraries}
We note that DoWhy is not optimised for \gls{rl} training. Its
intended use is in the big (not fast) data-regime. A fast, lightweight causal
inference package or library for Python would be of high utility for any
further investigations.

We use the Meta MBRL-Lib~\cite{Pineda2021MBRL} as a harness for this work. For
the learning agents, we experimented with both a \gls{sac} agent provided by
MBRL-Lib, and a \gls{ppo} agent provided by \gls{sb3}~\cite{stable-baselines3}.
Most of our experimentation and results are conducted with the \gls{ppo}
agent. Training visualisation is provided with TensorBoard, which is part of
the TensorFlow~\cite{tensorflow2015whitepaper} package. Our \gls{nn}
models are constructed using PyTorch~\cite{paszke2017automatic}. On the
hardware side, we accelerate training using an NVIDIA 3060Ti/RTX6000 and
CUDA~\cite{cuda} where possible.

\subsection{Experimental set-up and training phase}
\label{ssec:exp-set-up}
We trained three types of agents in the four scenarios as
described in Section~\ref{sec:cybersecscenario}. Our research hypothesis in this work is that a causally-aware agent leveraging expert knowledge regarding the cause and effect dynamics shaping the value of a reward would outperform causally-blind agents. Therefore, our experimental set-up compares the proposed causally-aware \gls{ppo} agent against its conventional model-free and \gls{nn} model-based versions. Thus, the three distinct agent types are:

\begin{itemize}
\item a model-free \gls{ppo} agent, provided through \gls{sb3}.
\item a model-based \gls{ppo} agent, equipped with a \gls{nn}-based transition model $T$ and rewards model $R$, referred to as \gls{nn} agent.
\item our proposed model-based \gls{ppo} agent, equipped with a \gls{nn}-based transition model $T$ and a causally-aware rewards model $R$, referred to as causal or \gls{caics} agent.
\end{itemize}

\begin{table}[htb]
    \centering
    \begin{tabular}{llp{3cm}p{3cm}}
        \toprule
        \textbf{Algorithm}   & \textbf{Scenario}               & \textbf{\# of agents for} & \textbf{\# of agents for} \\
                            &                & \textbf{standard reward} & \textbf{\gls{hvt} reward} \\
        \midrule                                                                                     \\
        Our Algorithm        & High red skill, medium network: & $7$ & $11$                             \\
                             & High red skill, small network:  & $8$ & $12$                              \\
                             & Low red skill, medium network:  & $8$ & $13$                              \\
                             & Low red skill, small network:   & $9$ & $13$                              \\
                             & \textbf{Total}                  & $32$ & $49$                             \\
        Model-Free           & High red skill, medium network: & $8$ & $11$                              \\
                             & High red skill, small network:  & $9$ & $10$                              \\
                             & Low red skill, medium network:  & $8$ & $10$                              \\
                             & Low red skill, small network:   & $10$ & $13$                             \\
                             & \textbf{Total}                  & $35$ & $44$                             \\
        \gls{nn} Model-Based & High red skill, medium network: & $7$ & $12$                              \\
                             & High red skill, small network:  & $8$ & $09$                              \\
                             & Low red skill, medium network:  & $8$ & $13$                              \\
                             & Low red skill, small network:   & $9$ & $12$                              \\
                             & \textbf{Total}                  & $32$ & $46$                             \\
        Overal total         & & 99 & 139 \\
        \bottomrule
    \end{tabular}
    \caption{Number of agents trained for each repeated experiment across each scenario and reward function. Note that each of the agents listed was trained for $128K$ steps, with a maximum duration of $500$ steps in a game. Thus, a resulting $(99 + 139)*128K \approx 30.5$ million steps in \gls{yt}.}
    \label{tab:counts}
\end{table}

During training, each agent was trained under each scenario multiple rounds, as detailed in Table \ref{tab:counts}. Specifically, there were $99$ and $139$ agents trained with standard and \gls{hvt} reward function, respectively. Each agent was trained for $128$K steps, thus, resulting in a total of $(99 + 139)*128$K $\approx 30.5$ million steps in the \gls{yt} environment. We note that, for some general \gls{rl} use cases, this value may be a small amount of experience for a model-free \gls{ppo} agent. However,
at $128$K steps, a convergence is observed in all three agent types, in terms of training loss as seen Fig. \ref{fig:tbvizappend} and discussed in section \ref{sec:results}. In addition, a convergence to the scenario's max episode length of $500$ steps was clearly observed for the \gls{nn} model-based and causal agents. Thus, $128$K steps is assigned for all agents for comparison purposes.

    The Bellman discount factor, gamma, was
fixed at $0.99$ (the \gls{sb3} default), and the rollout buffer sizes were
fixed to $256$ per environment. Both model-based methods were permitted a very
large burn-in phase, of $500$K steps, in order to ensure that the model was
calibrated, and to ensure that we are comparing the best performing agents in each
instance
. During training, we monitor:
\begin{itemize}
    \item The mean, over the last 100 (the default \gls{sb3} value) policy updates, for episode length and rewards, which
          is our main diagnostic for observing `learning' an action correctly (Fig. \ref{fig:tbvizappend}a and \ref{fig:tbvizappend}b).
    \item The explained variance between the value function and observed returns (a
          measure akin to the standard $R^2$, of goodness-of-fit) calculates if value function is a good predicator of the returns. Explained variance
          ranges from $-\infty$ to $1$, with $1$ indicating that the value function can
          perfectly predict future returns. This is a measure of the fidelity of the
          variance of the critic within the \gls{ppo} actor-critic agent (as illustarted in Fig. \ref{fig:tbvizappend}c).
    \item Training loss decomposed into policy gradient, value and entropy losses as seen in Fig. \ref{fig:tbvizappend}f, \ref{fig:tbvizappend}e and \ref{fig:tbvizappend}d, respectively. \gls{ppo} is a policy gradient method. Therefore, it's total loss calculation includes a loss element, referred to policy gradient loss, based on gradients of expected rewards with respect to policy parameters. Secondly, the value loss described the error between the predicted value function and the actual rewards obtained from the environment. Minimising this type of loss would lead to more accurate predictions of future rewards. Finally, the entropy loss encourages the agent to keep exploring actions by penalising low-entropy policies. Therefore, this behaviour maintains a level of randomness when an agent takes actions, ensuring that the policy does not become too deterministic.
\end{itemize}

\section{RESULTS}\label{sec:results}
In this section we present results for the training and evaluation of our on-policy algorithm~\ref{algo:onpolicy}. All results refer to the use of the standard rewards function, unless explicitly mentioning the \gls{hvt} rewards function (Section \ref{sec:hvt-results}). 

\subsection{Training phase metric performance}
\label{ssec:training}

\begin{figure}[htb]
    \centering
    \begin{subfigure}{0.5\textwidth}
        \centering
        \includegraphics[width=0.99\textwidth]{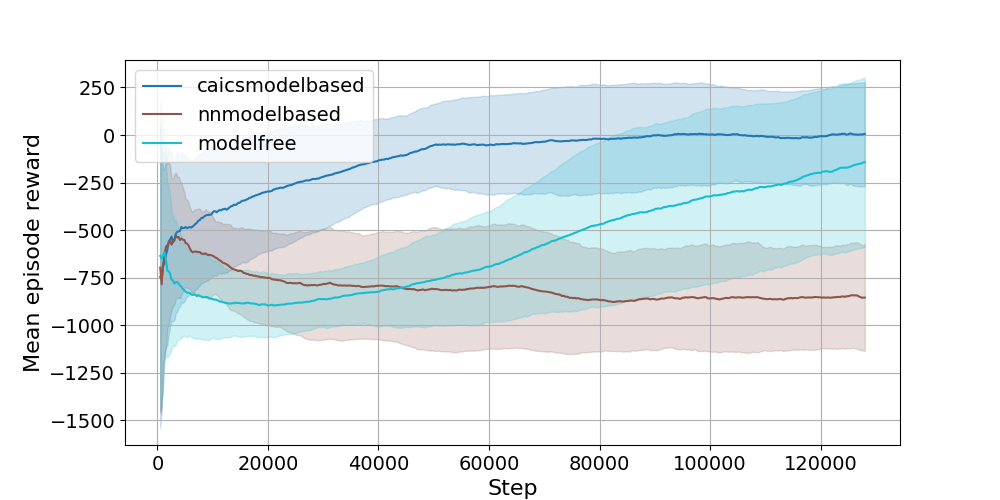}
        \captionsetup{width=0.8\textwidth}
        \caption{Learning behaviour based on the mean episode reward for each algorithm against the number of steps.}
    \end{subfigure}%
    \begin{subfigure}{0.5\textwidth}
        \centering
        \includegraphics[width=0.99\textwidth]{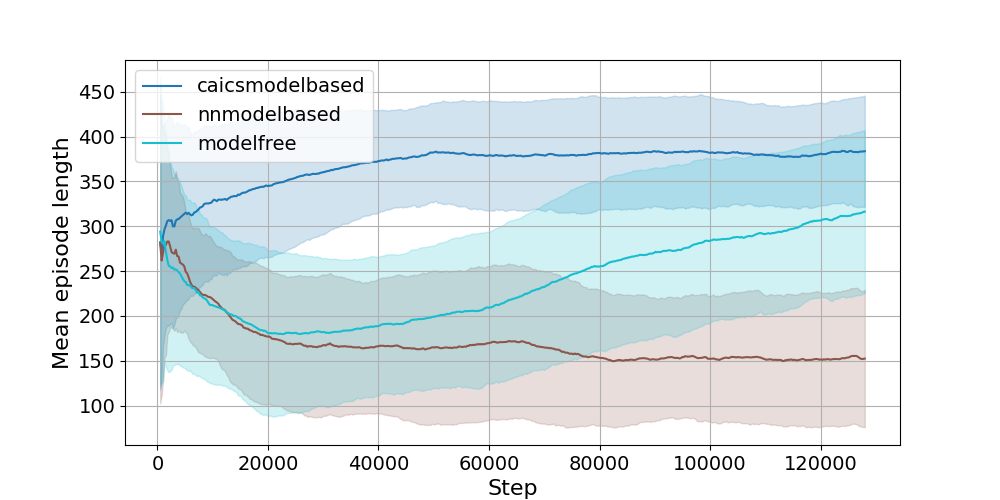}
        \captionsetup{width=0.8\textwidth}
        \caption{Learning behaviour based on the mean episode length for each algorithm against the number of steps.}
    \end{subfigure}
    \begin{subfigure}{0.5\textwidth}
        \centering
        \includegraphics[width=0.99\textwidth]{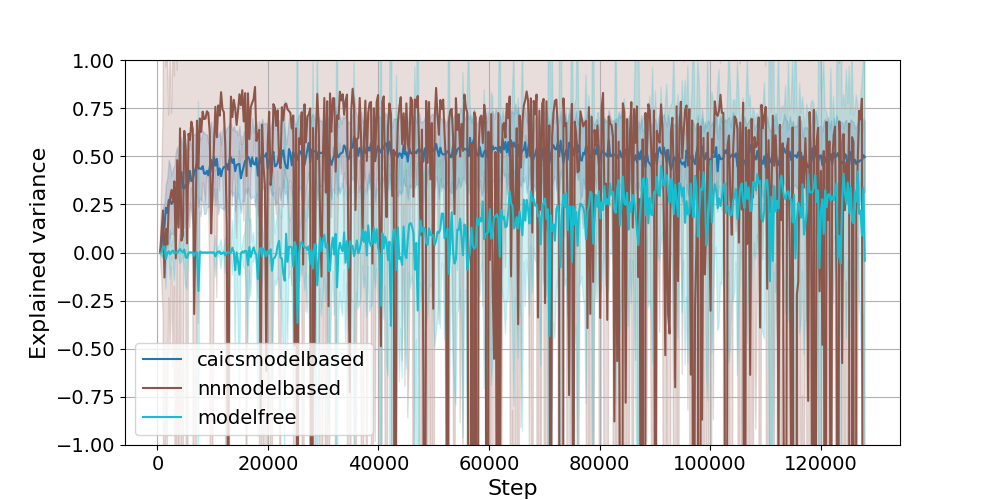}
        \captionsetup{width=0.8\textwidth}
        \caption{Explained variance for each algorithm against the number of steps. The explained variance for the \gls{nn} agent has a very bursty behaviour, indicating a convergence issue with its learning behaviour.}
    \end{subfigure}%
    \begin{subfigure}{0.5\textwidth}
        \centering
        \includegraphics[width=0.99\textwidth]{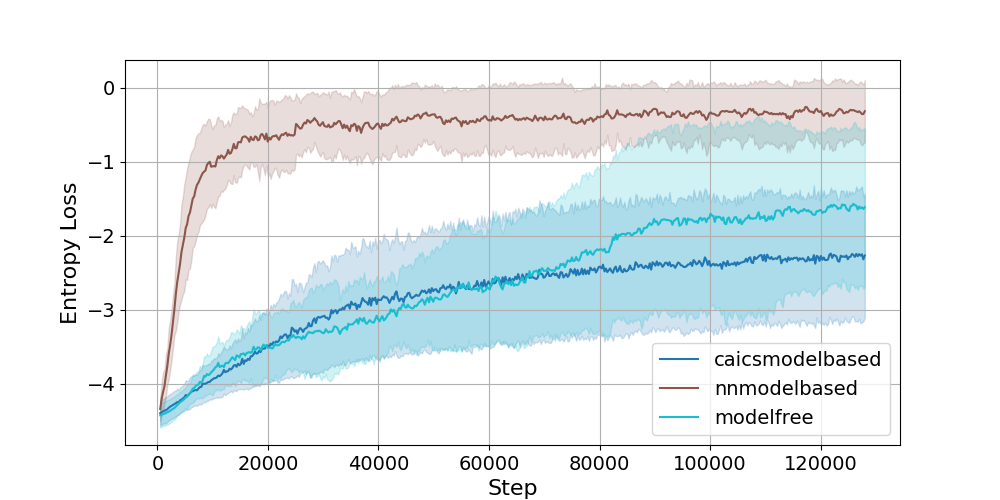}
        \captionsetup{width=0.8\textwidth}
        \caption{An entropy loss value approaching zero indicates an agent becoming more certain on which action to deploy.}
    \end{subfigure}
    \begin{subfigure}{0.5\textwidth}
        \centering
        \includegraphics[width=0.99\textwidth]{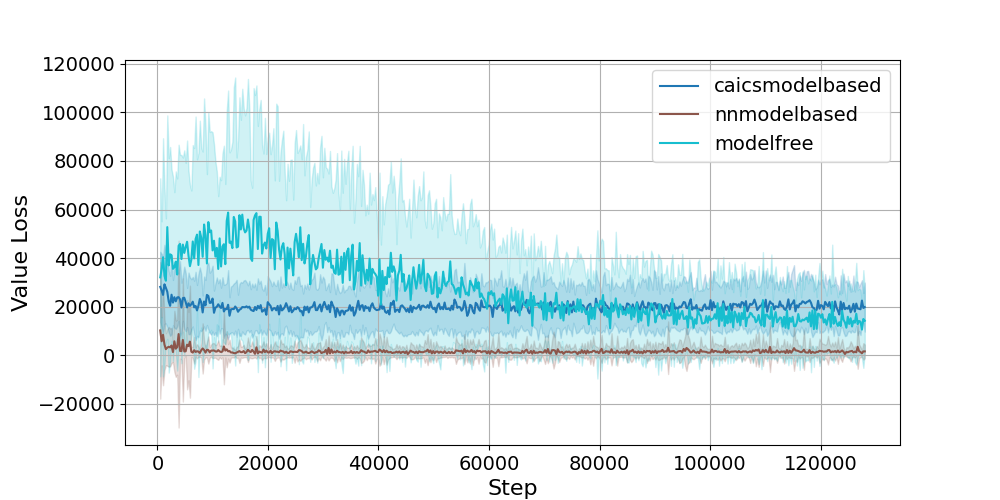}
        \captionsetup{width=0.8\textwidth}
        \caption{Value loss for each algorithm against the number of steps. The value loss is an indication of how well the agent estimates future rewards.}
    \end{subfigure}%
    \begin{subfigure}{0.5\textwidth}
        \centering
        \includegraphics[width=0.99\textwidth]{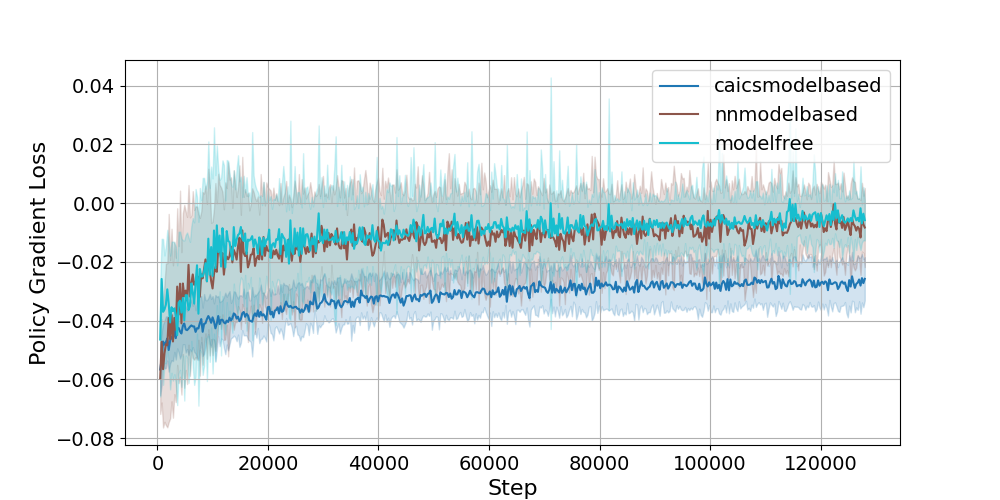}
        \captionsetup{width=0.8\textwidth}
        \caption{Policy gradient loss for each algorithm against the number of steps. The trend of the loss (decreasing with the number of steps) is where the focus is, rather than the absolute value.}
    \end{subfigure}
    \caption{Six rollout metrics for each of the three algorithms evaluated: model-free, \gls{nn} model-based and our proposed ``CAICS", causal inference driven algorithm. The graphs are aggregation from multiple runs, as detailed in Section \ref{ssec:exp-set-up}, with each run encompassing $50$ \gls{yt} simulated games.}
    \label{fig:tbvizappend}
\end{figure}

As seen in Fig. \ref{fig:tbvizappend}a, b, the rollout metrics of mean episode rewards and mean episode length for the causal agent are performing better than either of the other two methods. The learning behaviour for the causally-aware and model-free
agents indicates an increasing rewards as it gets trained. The NN model-based has a swift pick on its reward early on but then drops. The proposed CAICS algorithm achieves higher mean episode rewards than the rest. The behaviour of the mean episode length is similar to the behaviour of the mean episode reward, and the CAICS agent achieves higher mean episode rewards than the rest, indicating a longer
longevity throughout the duration of the game.

The \gls{nn} model-based agent performed poorly across these rollout metrics. This may be attributed to the fact that
training a single \gls{nn} on both rewards and dynamics was found to be much
harder than training a network to predict the transition dynamics alone. This may also be the
reason that there is not much observable advantage to using the neural network
model-based agent over the model-free agent. The amount of modelling error with the \gls{nn} approach is
negating the benefits of sample efficiency over the model-free agent. This type of modelling error was something we did not see in
    the rewards obtained using the \gls{scm}, which generally correlate well with
    \gls{yt} (see Subsection ~\ref{sec:rewcomp}). 

We note that within our results it is possible to observe policy collapse.
Because this was distributed evenly across agent types, as well as the fact
each of the methods is subject to two-of-the-three items in the `deadly triad' (i.e. function approximation and bootstrapping) 
for \gls{rl} systems~\cite{sutton2018reinforcement}, we do not believe the system
described in Algorithm \ref{algo:onpolicy} is a fundamental cause of
this policy colapse behaviour. Instead, the root of this policy collapse is a commonly seen and
known issue with \gls{rl} when applied to large and complicated systems.

The explained variance (Fig. \ref{fig:tbvizappend}c) for all algorithms is increasing from the onset of the runs. The causally-aware \gls{caics} agent seems to be the most stable one and model-free has a visible increase in its value. However, for the \gls{nn} model-based algorithm, despite the higher explained variance values, the metric manifests very bursty behaviour, indicating a convergence issue with the agent's learning.
     
The change in entropy loss reflects an agent moving from a random policy, with
entropy loss equal to the logarithm of the dimension of the action space, i.e.
$-\ln{d_a}=-\ln(72)$ in the case of a small network ($18$ nodes $*$ $4$ actions). This is the entropy of a maximally
random policy, moving towards a policy with less entropy. In other words, an entropy loss value approaching zero indicates an agent becoming more certain on which action to deploy. For all types of agents, the entropy loss is decreasing with an increasing number of steps.

In terms of value and policy gradient loss, all agent types seem to converge early on, with the exception of the value loss for the model-free agent. By comparing these losses between the \gls{caics} algorithm and either the model-free or model-based, it is visible that \gls{caics} manifests slightly higher loss. However, it's shaded area, which depicts the standard deviation, shows much smaller variability, indicating a smoother learning behaviour.

\subsection{Evaluation phase metrics}
\label{ssec:evaluation}
We also periodically measure instantaneous scores of additional evaluation
metrics for the agent by pausing training to complete an evaluation round. Specifically, during training (section \ref{ssec:training}), we save the best agent, according to the highest win-rate that each agent achieves. 
The evaluation was carried out $128$ times during training and each evaluation round consisted of $50$ \gls{yt} games. This evaluation cycle is constructed by preparation of a secondary environment, identical but independent to the training environment. We evaluate our agents over $50$ games using
deterministic policy sampling (i.e. performing the highest probability action rather than randomly sampling from the distribution) in this secondary environment, and record:
\begin{itemize}
    \item How many games our blue agents were able to `win' against the red agent, referred to as
          the `win-rate'.
    \item The mean (and standard deviation) episode length over those games.
\end{itemize}
We found it illustrative to consider how \textit{gracefully} agents interact with \gls{yt}. Given that agents trained within \gls{yt} have a preference for using node isolation to win games (causing availability impact), and that the spread of compromise can cause other (integrity or confidentiality) impacts, we found it helpful to also keep record of:
\begin{itemize}
    \item The percentage and standard deviation of the proportion of the network that is
          isolated upon a blue agent win.
    \item The percentage and standard deviation of the proportion of the network which is
          compromised upon a blue win.
\end{itemize}
Besides the winning/losing statistics of the game, the above metrics allow us to build a picture of the network's general health based on isolated and compromised nodes. All of the above metrics are supported by the \gls{yt} simulation engine and provide context on the overall ``health" of the network, besides simple win rate statistics. 

\subsection{Agent performance across all scenarios for each evaluated algorithm}
\begin{figure}[!htb]
    \centering
    \begin{subfigure}{0.5\textwidth}
        \centering
        \includegraphics[width=0.99\textwidth]{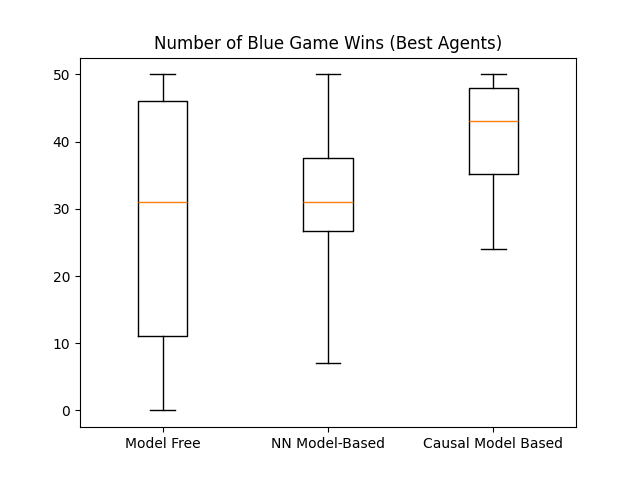}
    \end{subfigure}%
    \begin{subfigure}{0.5\textwidth}
        \centering
        \includegraphics[width=0.99\textwidth]{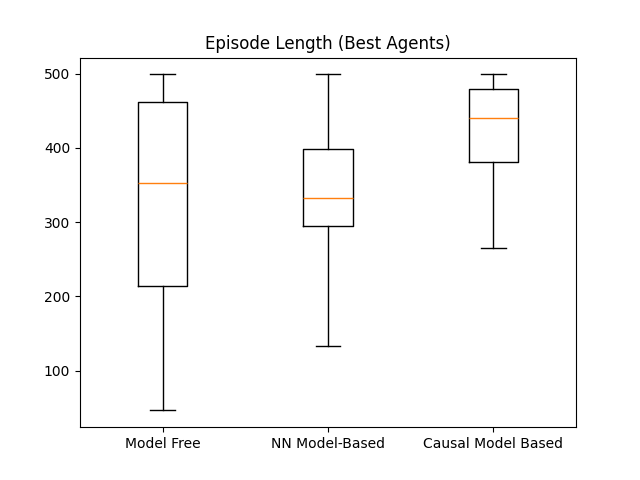}
    \end{subfigure}
    \begin{subfigure}{0.5\textwidth}
        \centering
        \includegraphics[width=0.99\textwidth]{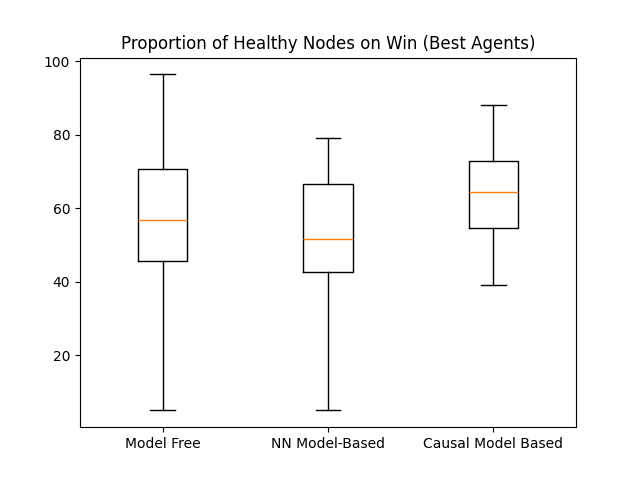}
    \end{subfigure}%
    \begin{subfigure}{0.5\textwidth}
        \centering
        \includegraphics[width=0.99\textwidth]{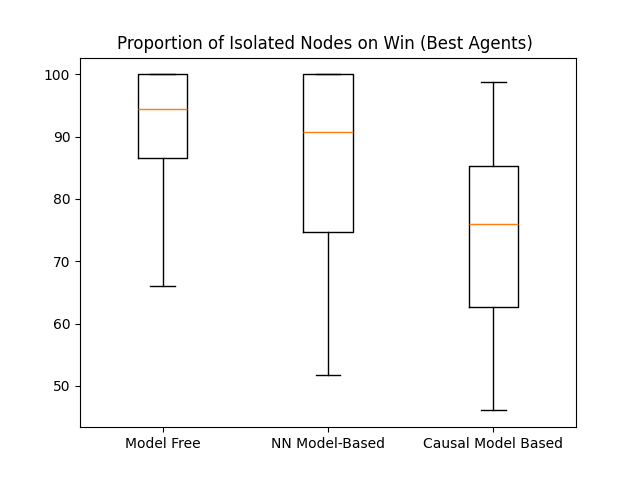}
    \end{subfigure}
    \caption{Box-and-whisker plots detailing best agent (from $50$ runs) evaluation performance across all the scenarios using standard rewards function.}
    \label{fig:resultsgrid}
\end{figure}

Fig. \ref{fig:resultsgrid} shows box-and-whisker plots corresponding to results of the best evaluation round ($128$ evaluation rounds, each running $50$ \gls{yt} games as mentioned in section \ref{ssec:evaluation}) for each of the three agent types, across all four scenarios. 

As shown in Fig. \ref{fig:resultsgrid}, the rewards from the proposed causally aware agent outperform the \gls{nn} model-based agent across the evaluation metrics. That being said, the \gls{nn} model-based
solution does show less overall variance as well as generally less isolated node
proclivity than the model-free agent. The causal agent also
outperforms the model-free agent, which was to be expected due to the
sample-restricted training.

Across all scenarios 
the causal agent 
obtains a higher win-rate during evaluation. Furthermore, when the agent does
win \gls{yt}, there are more healthy nodes and a lower number of isolated nodes
compared to the benchmarks. Table \ref{tab:ind-counts} shows the median values of all evaluation metrics, as illustrated in Fig. \ref{fig:resultsgrid}, for each algorithm across all experiment runs using the standard reward function. Based on these values, the performance improvement, as shown in Table  \ref{tab:counts-nn}, is calculated by: 

\begin{equation}
\label{eq:perf-perc}
\text{Performance improvement} = \frac{\text{Causal median value} - \text{\gls{nn} Model Based value}}{\text{Causal median value}} * 100\%
\end{equation}

and similarly for the model-free agent, as shown in Table \ref{tab:counts-mf}. For brevity we do not include a Table with the individual median values for the \gls{hvt}  reward function experiments, but rather only present the percentage performance increase at the second half of Tables \ref{tab:counts-nn} and \ref{tab:counts-mf}.

\begin{table}[htb]
    \centering
    \begin{tabular}{c|ccc}
        \toprule
         Metric:  & Model Free  & \gls{nn} Model Based & Causal Model Based \\
         \midrule
         BA Wins & 31\% & 31\% & 43\% \\
         Episode Length & 353.14 & 333.11  & 439.71 \\
         Healthy nodes on win & 56.66\% & 51.73\% & 64.35\% \\
         Isolated nodes on win & 94.5\% & 90.79\% & 76\%\\
         \bottomrule
    \end{tabular}
    \caption{Median values of each metric for each evaluated algorithm using the standard reward function, as illustrated in Fig. \ref{fig:resultsgrid}. Based on these values, the performance improvement with the standard reward function is calculated in Tables \ref{tab:counts-nn} and \ref{tab:counts-mf} using Eq. \ref{eq:perf-perc}.}
    \label{tab:ind-counts}
\end{table}

Quantitative results for each individual scenario comparing the performance of our causal agents against the \gls{nn} and model-free can be found in Tables \ref{tab:counts-nn} and \ref{tab:counts-mf}, respectively. Overall performance, in terms of blue game wins, exceeded that of both
model-free and \gls{nn} model-based agents by $28$\% (calculated from the median values in Table \ref{tab:ind-counts}: $($43$\%-$31\%$)/$43$\%$). This increase in performance for the causal agent is also manifested in terms of episode length, indicating the longevity of the agent. Specifically, the episode length is higher by $20$\% and $24$\% in comparison to the model-free and \gls{nn} model-based agents, respectively. In terms of number of healthy nodes at the end of the game, the results improved by $12$\% and $20$\% against the model free and \gls{nn} agents, respectively. Finally, in terms of number of isolated nodes at the end of the game, our causal agent has a $24$\% improvement against model free and $19$\% against model-based agents.

\begin{table}[htb]
    \centering
    \begin{tabular}{l|cccc}
        \toprule
        \textbf{Reward \& Scenario}              & \textbf{Blue Wins} & \textbf{Episode Length} & \textbf{Healthy Nodes} & \textbf{Isolated Nodes} \\
        \midrule
        \textbf{Standard Rewards}              &  &  &  &  \\
        Overall                        & $28$\%             & $24$\%                  & $20$\%                 & $19$\%                  \\
        High red skill, medium network & $13$\%             & $11$\%                  & $6$\%                  & $4$\%                   \\
        High red skill, small network  & $39$\%             & $37$\%                  & $12$\%                 & $9$\%                   \\
        Low red skill, medium network  & $17$\%             & $10$\%                  & $23$\%                 & $17$\%                  \\
        Low red skill, small network   & $23$\%             & $20$\%                  & $11$\%                 & $42$\%                  \\
        \midrule
        \textbf{\gls{hvt} Rewards}              &  &  &  &  \\
        Overall                        & $17$\%             & $12$\%                  & $23$\%                 & $18$\%                  \\
        High red skill, medium network & $33$\%             & $30$\%                  & $22$\%                 & $-2$\%                  \\
        High red skill, small network  & $12$\%             & $11$\%                  & $3$\%                  & $2$\%                   \\
        Low red skill, medium network  & $24$\%             & $15$\%                  & $27$\%                 & $24$\%                  \\
        Low red skill, small network   & $-11$\%            & $-9$\%                  & $24$\%                 & $39$\%                  \\
        \bottomrule
    \end{tabular}
    \caption{Improvement for our causally-aware algorithm over \gls{nn} model-based using the standard reward function (top of table) and \gls{hvt} reward function (bottom of table).}
    \label{tab:counts-nn}
\end{table}

\begin{table}[htb]
    \centering
    \begin{tabular}{l|cccc}
        \toprule
        \textbf{Reward \& Scenario}              & \textbf{Blue Wins} & \textbf{Episode Length} & \textbf{Healthy Nodes} & \textbf{Isolated Nodes} \\
        \midrule                                                                        
        \textbf{Standard Rewards}              &  &  &  &  \\                           
        Overall                        & $28$\%             & $20$\%                  & $12$\%                 & $24$\%                  \\
        High red skill, medium network & $25$\%             & $22$\%                  & $-2$\%                 & $19$\%                  \\
        High red skill, small network  & $-1$\%             & $-1$\%                  & $-8$\%                 & $23$\%                  \\
        Low red skill, medium network  & $68$\%             & $42$\%                  & $25$\%                 & $7$\%                   \\
        Low red skill, small network   & $11$\%             & $7$\%                   & $15$\%                 & $52$\%                  \\
        \midrule
        \textbf{\gls{hvt} Rewards}              &  &  &  &  \\
        Overall                        & $40$\%             & $29$\%                  & $19$\%                 & $17$\%                  \\
        High red skill, medium network & $68$\%             & $62$\%                  & $17$\%                 & $7$\%                   \\
        High red skill, small network  & $0$\%              & $0$\%                   & $4$\%                  & $2$\%                   \\
        Low red skill, medium network  & $30$\%             & $19$\%                  & $28$\%                 & $24$\%                  \\
        Low red skill, small network   & $38$\%             & $29$\%                  & $3$\%                  & $53$\%                  \\     
        \bottomrule
    \end{tabular}
    \caption{Improvement for our causally-aware algorithm over model-free using the standard reward function (top of table) and \gls{hvt} reward function (bottom of table).}
    \label{tab:counts-mf}
\end{table}

\begin{figure}[h]
    \centering
    \begin{subfigure}{0.5\textwidth}
        \centering
        \includegraphics[width=0.99\textwidth]{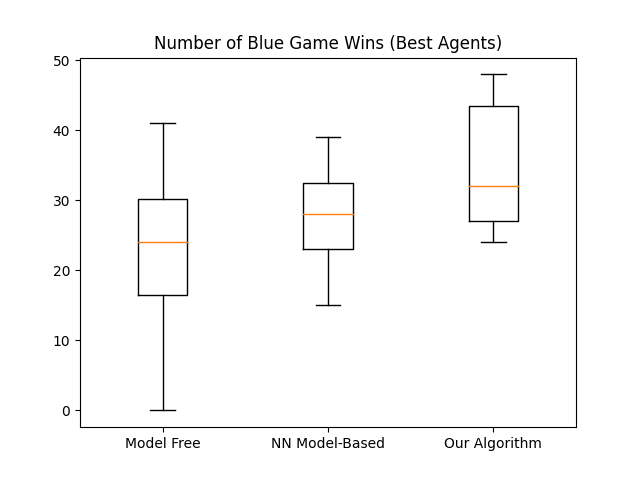}
    \end{subfigure}%
    \begin{subfigure}{0.5\textwidth}
        \centering
        \includegraphics[width=0.99\textwidth]{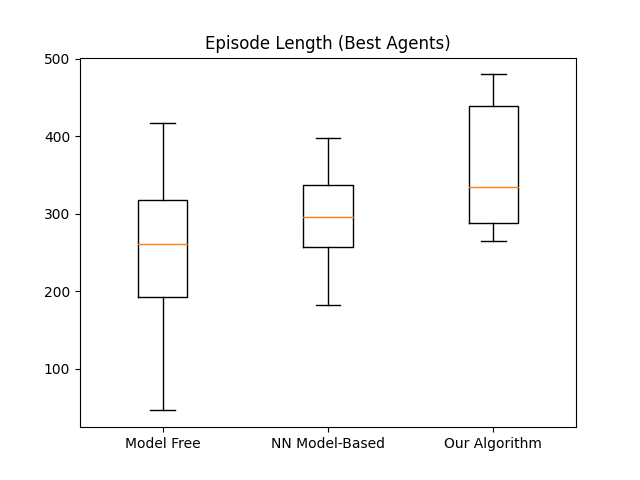}
    \end{subfigure}
    \begin{subfigure}{0.5\textwidth}
        \centering
        \includegraphics[width=0.99\textwidth]{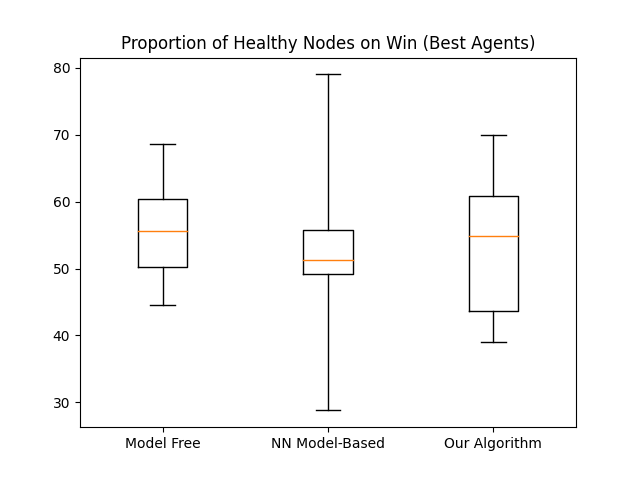}
    \end{subfigure}%
    \begin{subfigure}{0.5\textwidth}
        \centering
        \includegraphics[width=0.99\textwidth]{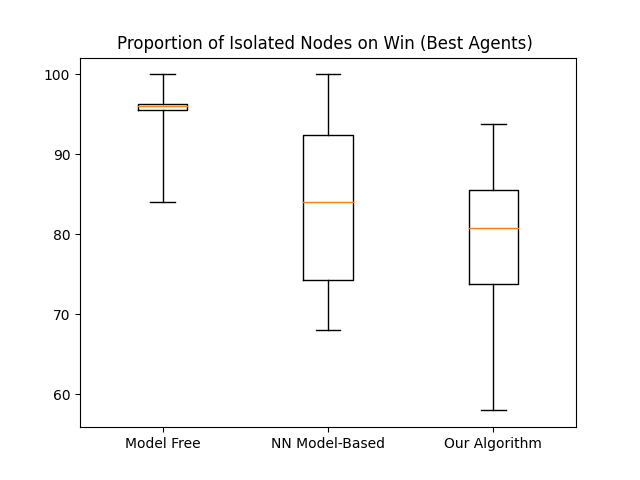}
    \end{subfigure}
    \caption{Box-and-whisker plots detailing best agent (from $50$ runs) evaluation performance for the ``high red skill, medium network" scenario using standard rewards function.}
    \label{fig:hrsmn}
\end{figure}

\begin{figure}[h]
    \centering
    \begin{subfigure}{0.5\textwidth}
        \centering
        \includegraphics[width=0.99\textwidth]{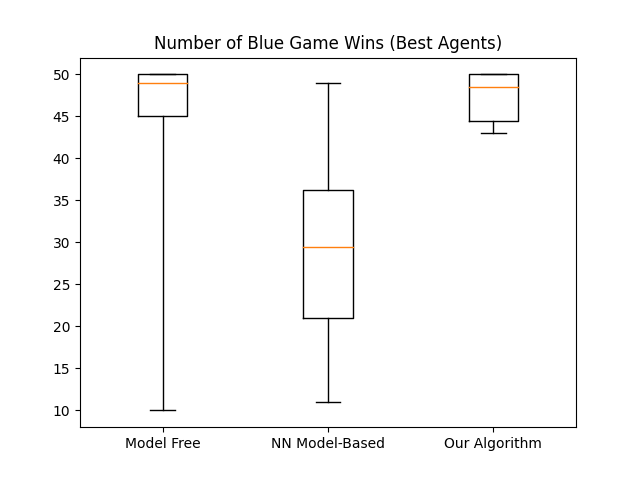}
    \end{subfigure}%
    \begin{subfigure}{0.5\textwidth}
        \centering
        \includegraphics[width=0.99\textwidth]{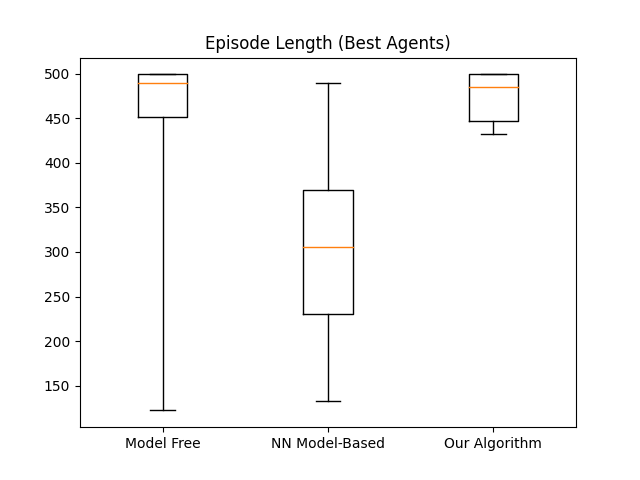}
    \end{subfigure}
    \begin{subfigure}{0.5\textwidth}
        \centering
        \includegraphics[width=0.99\textwidth]{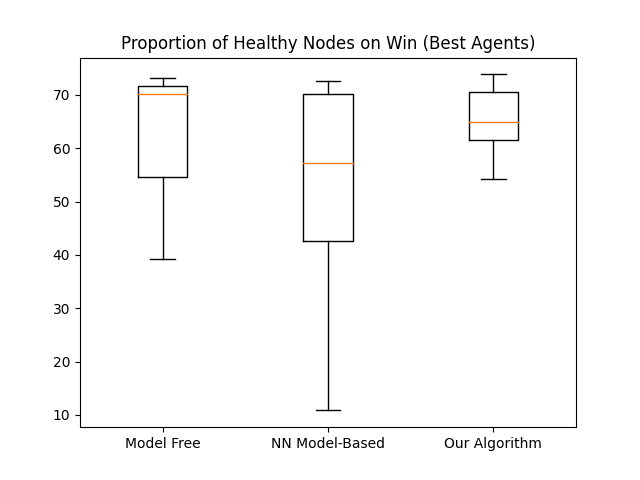}
    \end{subfigure}%
    \begin{subfigure}{0.5\textwidth}
        \centering
        \includegraphics[width=0.99\textwidth]{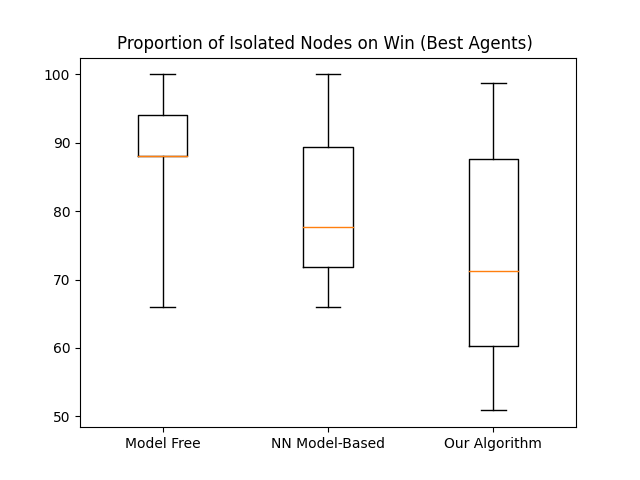}
    \end{subfigure}
    \caption{Box-and-whisker plots detailing best agent (from $50$ runs) evaluation performance for the ``high red skill, small network" scenario using standard rewards function.}
    \label{fig:hrssn}
\end{figure}

\begin{figure}[h]
    \centering
    \begin{subfigure}{0.5\textwidth}
        \centering
        \includegraphics[width=0.99\textwidth]{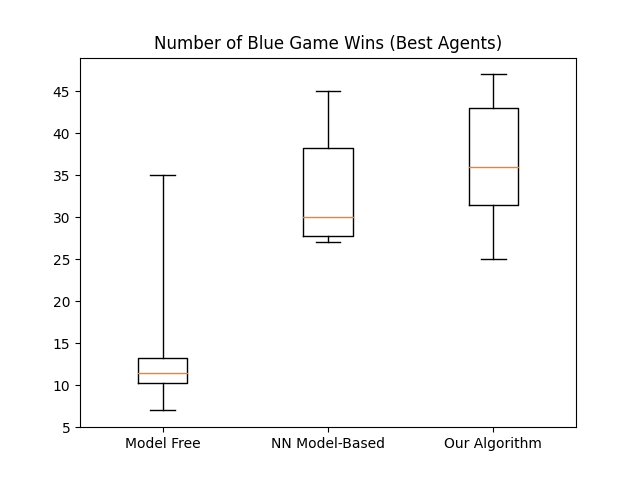}
    \end{subfigure}%
    \begin{subfigure}{0.5\textwidth}
        \centering
        \includegraphics[width=0.99\textwidth]{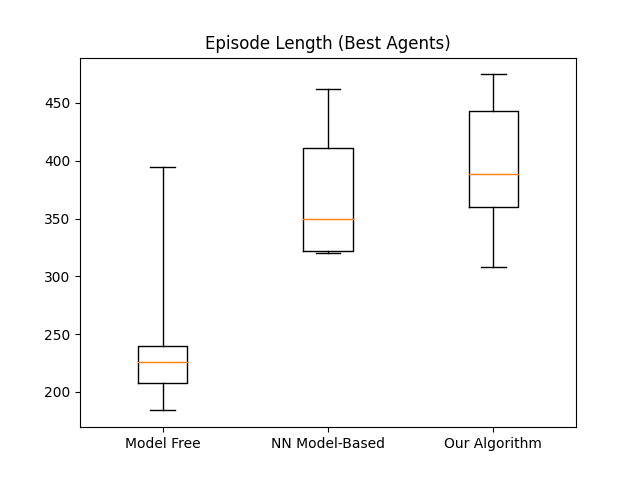}
    \end{subfigure}
    \begin{subfigure}{0.5\textwidth}
        \centering
        \includegraphics[width=0.99\textwidth]{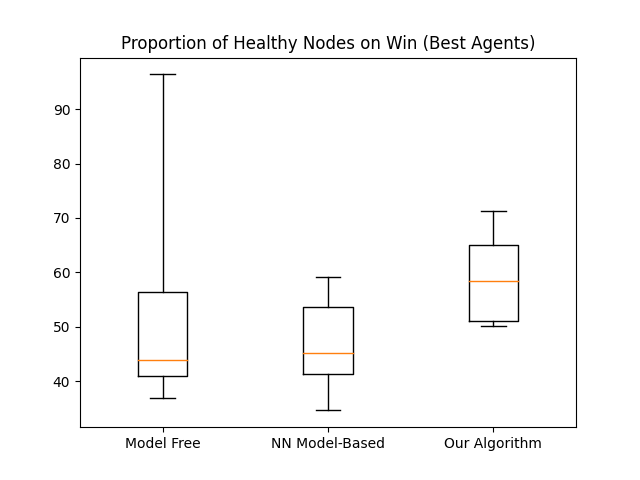}
    \end{subfigure}%
    \begin{subfigure}{0.5\textwidth}
        \centering
        \includegraphics[width=0.99\textwidth]{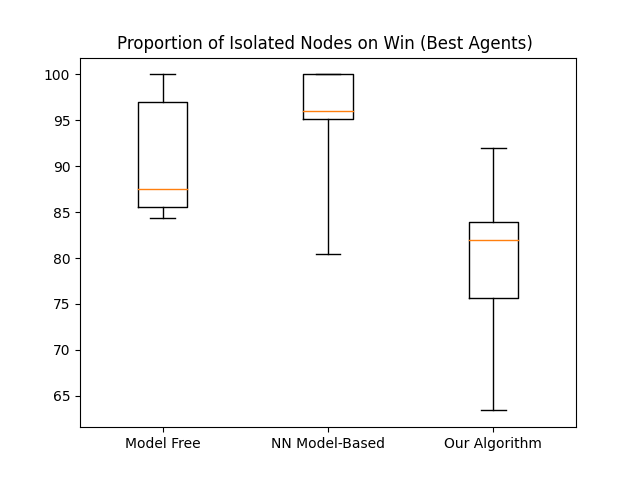}
    \end{subfigure}
    \caption{Box-and-whisker plots detailing best agent (from $50$ runs) evaluation performance for the ``low red skill, medium network" scenario using standard rewards function.}
    \label{fig:lrsmn}
\end{figure}

\begin{figure}[h]
    \centering
    \begin{subfigure}{0.5\textwidth}
        \centering
        \includegraphics[width=0.99\textwidth]{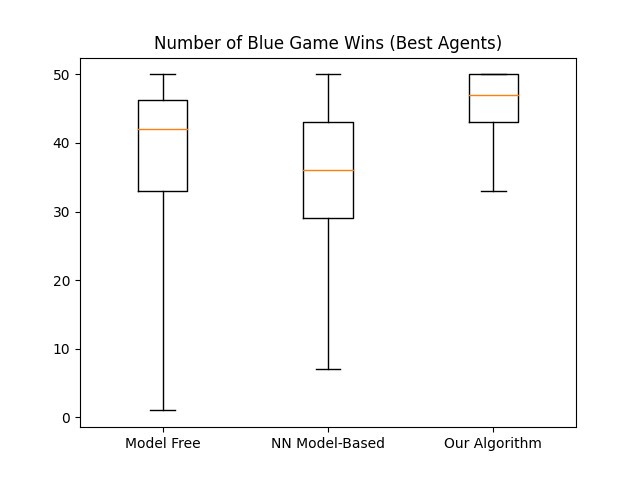}
    \end{subfigure}%
    \begin{subfigure}{0.5\textwidth}
        \centering
        \includegraphics[width=0.99\textwidth]{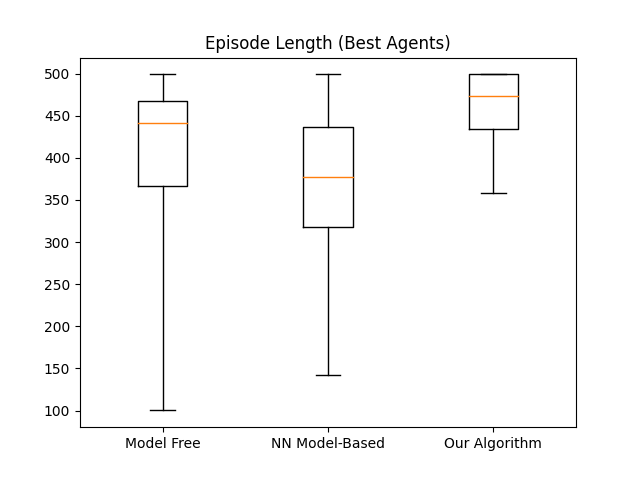}
    \end{subfigure}
    \begin{subfigure}{0.5\textwidth}
        \centering
        \includegraphics[width=0.99\textwidth]{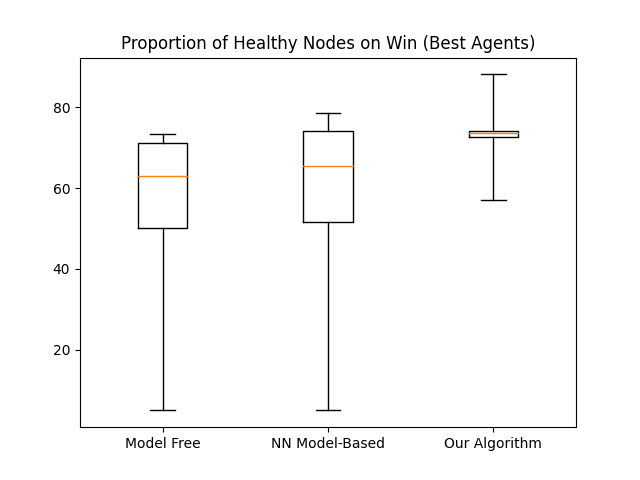}
    \end{subfigure}%
    \begin{subfigure}{0.5\textwidth}
        \centering
        \includegraphics[width=0.99\textwidth]{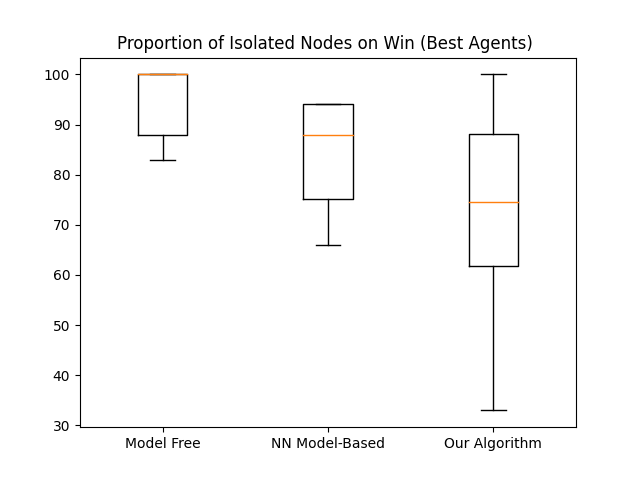}
    \end{subfigure}
    \caption{Box-and-whisker plots detailing best agent (from $50$ runs) evaluation performance for the ``low red skill, small network" scenario using standard rewards function.}
    \label{fig:lrssn}
\end{figure}

Box-and-whisker plots for each individual scenario are shown in Figures. \ref{fig:hrsmn}, \ref{fig:hrssn}, \ref{fig:lrsmn}, \ref{fig:lrssn}.  As seen in the figures, for nearly all scenarios, the proposed causally-aware approach has better median performance for all four metrics. The only exception is the ``High red skill, small network" scenario, where the model-free agent outperforms the causal and \gls{nn} agents in terms of healthy nodes metrics. In this scenario, the model-free is also on par in performance in comparison to the causal agent in terms of blue wins and episode length.

From the individual scenario results (Tables \ref{tab:counts-nn} and \ref{tab:counts-mf}), we note that the causally-aware blue agent achieves large percentage improvements against the \gls{nn} model-based agent, with respect to Blue Wins and Episode Length, in the small network scenarios. On the other hand, larger performance improvements for the metrics of Healthy and Isolated Nodes is occurring against a low red skill agent, independently of the network size. 

In contrast, when comparing the causally-aware agent against the model-free agent, the same conclusions as in the \gls{nn} case do not hold. In particular, the bottom half of Table \ref{tab:counts-mf} indicates large percentage improvement for the medium size network. However, it still holds that the Healthy and Isolated Nodes present large percentage improvements against a low red skill agent. Finally, the only non-significant ($-8$\%) drop in performance for the causally-aware agent happens against the model-free agent, during the ``High red skill, small network scenario", for the Healthy Nodes metric.

\subsection{\glsxtrshort{hvt} Reward Function}\label{sec:hvt-results}

\begin{figure}[htb]
    \centering
    \begin{subfigure}{0.5\textwidth}
        \centering
        \includegraphics[width=0.99\textwidth]{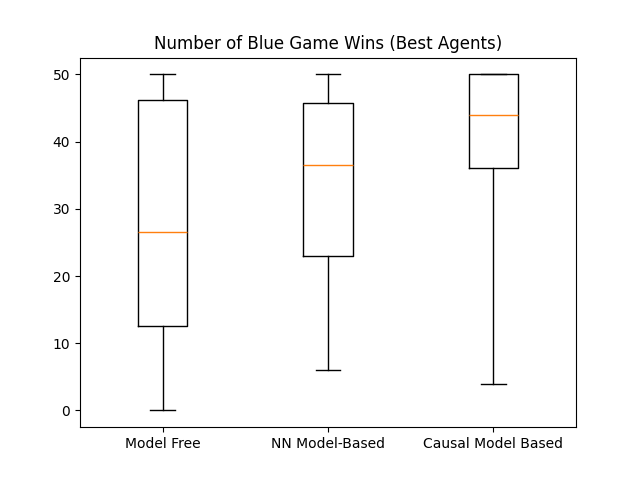}
    \end{subfigure}%
    \begin{subfigure}{0.5\textwidth}
        \centering
        \includegraphics[width=0.99\textwidth]{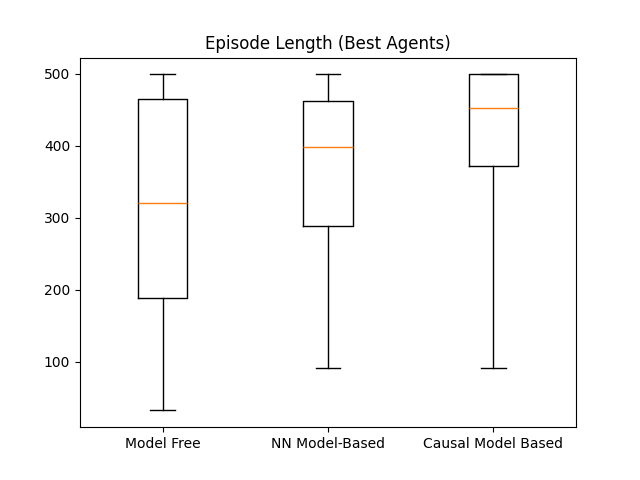}
    \end{subfigure}
    \begin{subfigure}{0.5\textwidth}
        \centering
        \includegraphics[width=0.99\textwidth]{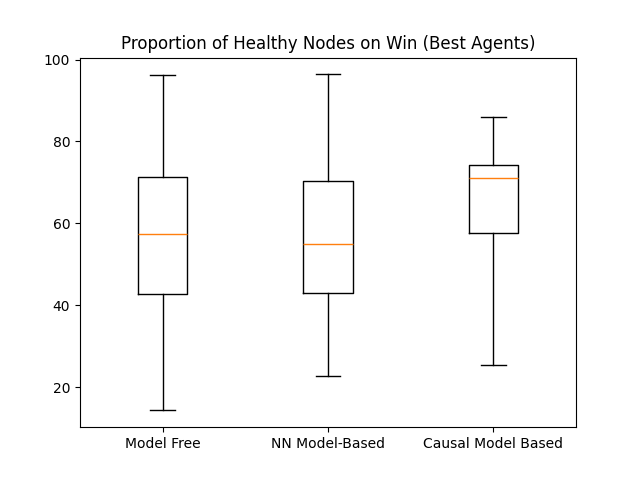}
    \end{subfigure}%
    \begin{subfigure}{0.5\textwidth}
        \centering
        \includegraphics[width=0.99\textwidth]{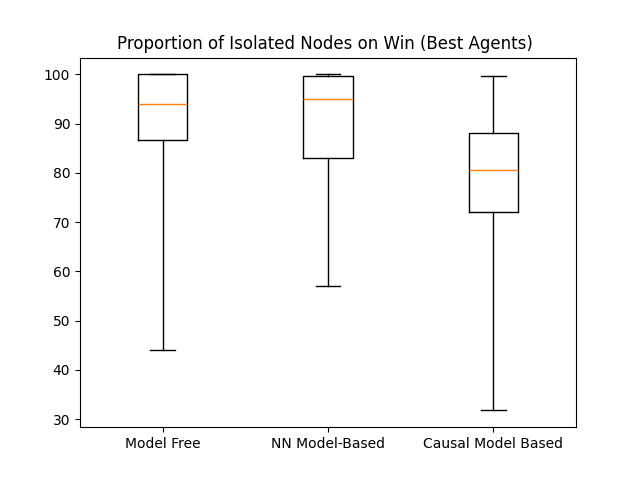}
    \end{subfigure}
    \caption{Box-and-whisker plots using the \glsxtrshort{hvt} reward function detailing best agent evaluation performance across all scenarios.}
    \label{fig:resultsgrid-hvt}
\end{figure}

As observed in Fig. \ref{fig:resultsgrid-hvt}, the \gls{hvt} rewards function modification did not
result in any noticeable degradation, with respect to the performance of the agent.
Specifically, in terms of blue wins and episode length, compared to the
standard reward function results (see Fig. \ref{fig:resultsgrid}), the \gls{hvt} reward function resulted in an
improvement for the \gls{nn} model-based agent and, to a lesser extent, for the
causally-aware agent. Note that the performance of the proposed causally-aware agent with the
standard reward function was already very high, so did not show such large
improvements as the \gls{nn} model-based agent. 

Again, in comparison to the standard rewards function, beyond the metrics of blue
agent wins and episode length, the \gls{hvt} reward function also led to an
improvement in the proportion of healthy nodes, but at a small increase in the
percentage of isolated nodes. 

Quantitative results for each scenario comparing the performance of our proposed agents against the model-free and \gls{nn}, using the \gls{hvt} reward function can be found at the bottom half of 
Tables \ref{tab:counts-nn} and \ref{tab:counts-mf}, respectively. 
In terms of ``blue wins", the overall performance metric exceeded that of model-free and \gls{nn} model-based agents by $40$\% and $17$\%, respectively. 

In terms of number of healthy nodes at the end of the game, the results improved by $19$\% and $23$\% against the model free and \gls{nn} agents, respectively. In terms of number of isolated nodes at the end of the game, the \gls{hvt} reward function leads to $17$\% and $18$\% improvement against the model free and \gls{nn} model-based approach. Note, that the number of isolated nodes may include any type of node, not just \gls{hvt} nodes. Note that the proposed \gls{hvt} reward function achieves these benefits in comparison to the standard reward function even though it strongly discourages applying disrupted actions on \gls{hvt} nodes. This is an important distinction as it is frequently observed for the standard reward function in \gls{yt} to lead to disconnected \gls{hvt} nodes. The only non-significant drop  in performance for the \gls{hvt} reward function is observed against the \gls{nn} model-based agent in the ``Low red skill, small network" scenario. Specifically the blue wins and episode length drop by $-11$\% and $-9$\%, respectively. 

Finally, another difference with the \gls{hvt} reward function is in the action
distribution results for each agent. The agents trained with the \gls{hvt}
reward function indicated, in some cases, a more balanced action distribution
during evaluation.

\subsection{Causal rewards fidelity comparison}
\label{sec:rewcomp}

\begin{figure}[htb]
    \centering
    \includegraphics[width=0.99\textwidth]{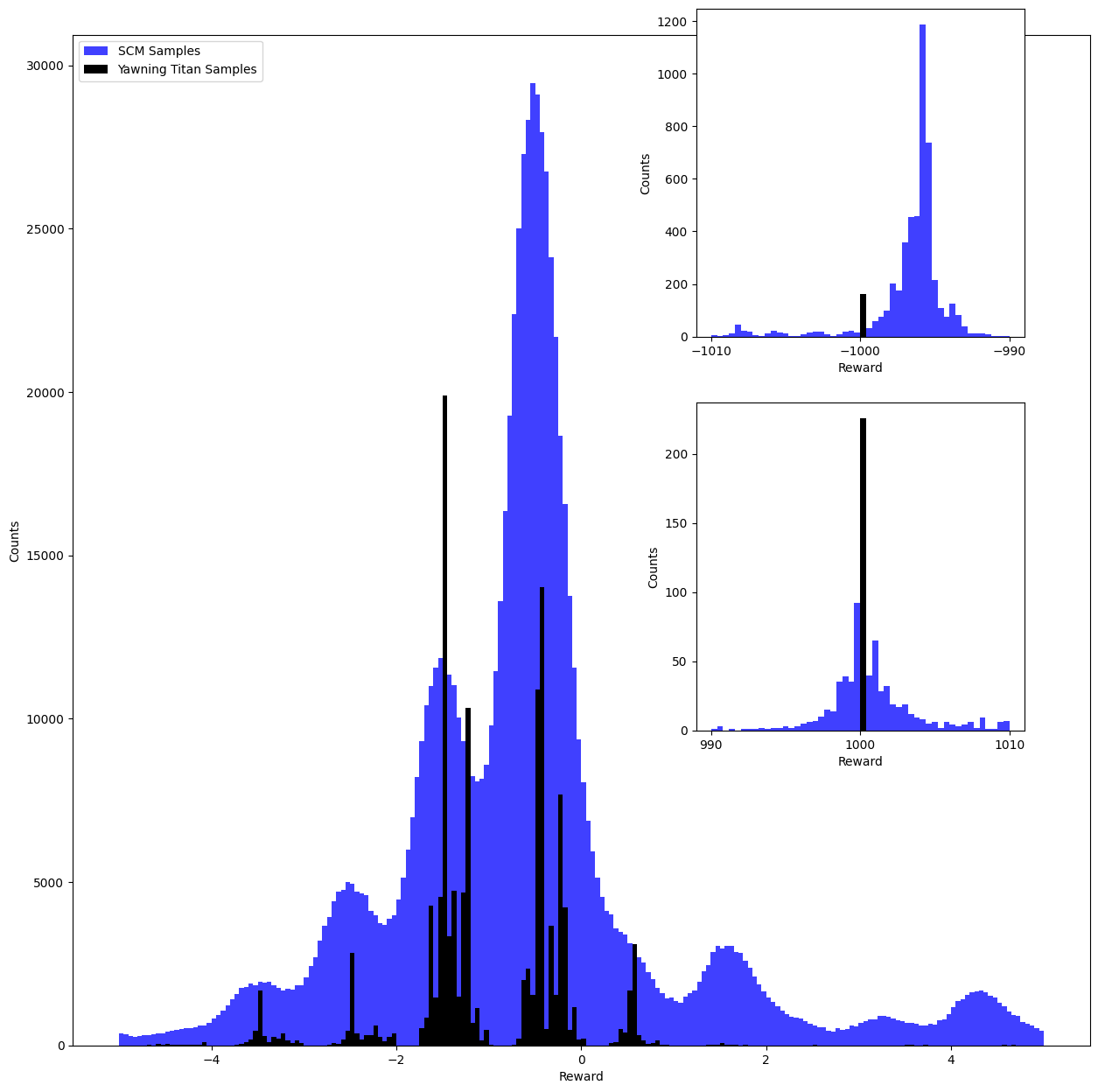}
    \caption{Comparison of rewards generated with the \glsxtrshort{yt} environment and utilising interventions on the \glsxtrshort{scm}, as illustrated in Fig.~\ref{fig:scm}. The inset plots show the edges [$-1010$ and $1010$] of the x-axis.}
    \label{fig:rewcomparison}
\end{figure}

In order to check the fidelity of our causal rewards model against \gls{yt}, we
log the \gls{scm}-generated and \gls{yt}-sampled reward values for a single
training run of Algorithm~\ref{algo:onpolicy} from the `high red skill, small
network' scenario. Fig.~\ref{fig:rewcomparison} is the result of this
recording. We note that despite \gls{yt} having a complex rewards structure,
there is good agreement between the shape of this and the \gls{scm} rewards
distribution, including both `tails' of the reward spectrum (although, the
losing condition appears to be calibrated a few units away from its true
value). This indicates that the \gls{scm} is able to accurately mimic both the
rewards for winning and losing, as well as the complex structure of the rewards
issued during an episode.

\begin{figure}[htb]
    \centering
    \includegraphics[width=0.99\textwidth]{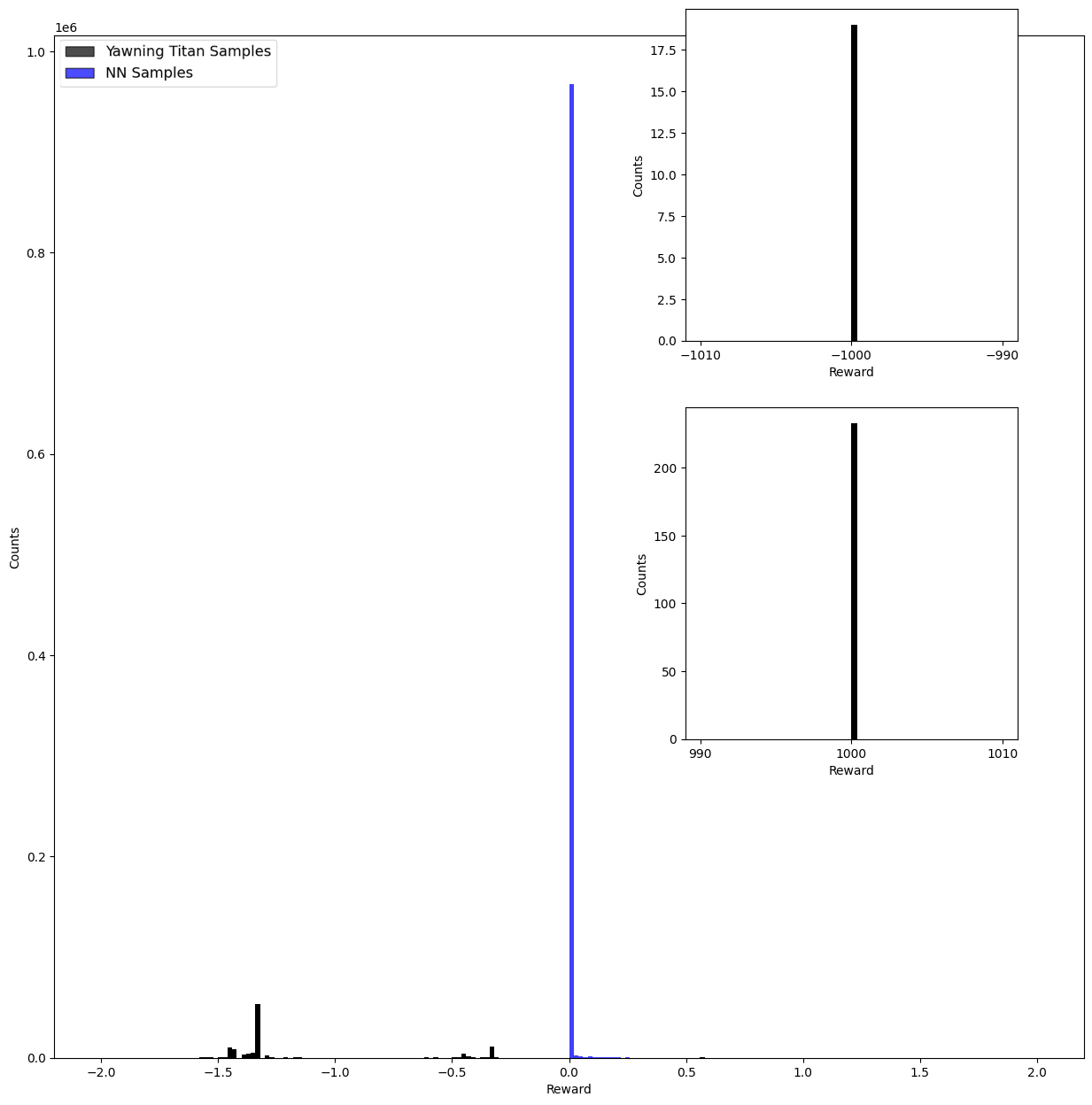}
    \caption{Comparison of rewards generated with the \glsxtrshort{yt} environment and the \glsxtrshort{nn} model-based approach. The inset plots show the edges around $-1000$ (agent loosing) and $1000$ (agent winning).}
    \label{fig:rewcomparison-nn}
\end{figure}

Similarly, the same approach is followed to compare the \gls{nn}-generated rewards against 
the \gls{yt}-sampled reward values from the `high red skill, small network' scenario. However, as seen in Fig.~\ref{fig:rewcomparison-nn}, the \gls{nn} sample rewards do not represent the rewards from the \gls{yt} environment as accurately as the \gls{scm} model. Note, the count of \gls{nn} samples is much larger because rewards from all $8$ simulated environments (as described in section \ref{sec:algorithm}) have been aggregated into the histogram, thus resulting into much higher reward counts than the ones from \gls{yt}. However, the important point is to focus on the distribution behaviour. Specifically, the \gls{yt} reward count peaks around $-1.4$ and values are mostly within the $[-1.5, -0.25]$ range. In contrast, the \gls{nn} reward count peaks around $0.01$. Furthermore, \gls{nn} fails to mimic both rewards for winning and losing states as illustrated in the `tails' of the rewards spectrum (top and bottom inset plots in Fig.~\ref{fig:rewcomparison-nn}), where even though we have \gls{yt} samples, there are no \gls{nn} samples.

\section{CONCLUSIONS}
\label{sec:conclusion}
The overarching aim of this work is to improve the performance of \gls{rl} agents when autonomously defending networks against cyber attacks. Through this work we have successfully integrated causal modelling together
with \gls{rl} algorithms and the \gls{yt} environment. This investigation
integrated multiple software frameworks, including MBRL-Lib, DoWhy and
\gls{sb3}. 

We have demonstrated how causal modelling can aid in creation of
trained \gls{rl} agents by reducing the required interactions with the training
environment needed to achieve optimal performance. This, to our knowledge, is
the first work of its kind. Our causal model is serving the role of a rewards model. This permits the
agent, \textit{in its model}, to represent the cause-and-effect of its own actions
and learn from that experience. 

Our approach is not limited to the scope of
cyber-security, since our causal algorithm is sufficiently generic. To apply our approach to a 
particular problem, one only needs to model the cause and effect \gls{scm} for that specific
environment. This approach can therefore be applied to any \gls{rl} challenge
where environmental rewards can be modelled. 

For \gls{arcd} \cite{arcd}, our approach is
compatible with the training environments developed by Dstl, such as \gls{yt} \cite{yt} or \gls{pa} \cite{pa}. Our algorithmic approach could be applied as an extension
to any standard model-free agent in the same way that was demonstrated with
\gls{sb3} \gls{ppo} in this work.

We have applied causal inference to an adversarial cyber security problem and
have shown that it is robust across four distinct scenarios, ensuring our
methods are robust against different red agent skill levels and network sizes. We have
optimised an \gls{rl} agent using a variety of methods, and we have reported on the
improved performance of our agent against causally-blind benchmarks through the
use of relevant metrics and visualisations. 

Specifically, we have investigated the
performance of our agent through the gamified `win-rate' metric, as well as
looking into a variety of ancillary training metrics for gaining insight on how,
\gls{rl} agents play, and win the game of \gls{yt}. We have also investigated
an alternative reward function to discourage the agent from applying
mitigation actions on the \gls{hvt} node, which would limit impact on the \gls{cia} requirements and the network's mission function.

Overall, for the proposed \gls{hvt} rewards function, the performance of our approach, in terms of blue game wins, exceeded that of model-free and \gls{nn} model-based agents by $40$\% and $17$\%, respectively. In addition, the overall ``healthy nodes" performance improvement was $19$\% and $23$\%  against the model-free and \gls{nn} model-based agents, respectively. Finally, the overall ``isolated nodes" metric was improved by $17$\% and $18$\%, against the model-free and \gls{nn} model-based agents, respectively.

\section{FUTURE WORK}
\label{sec:future-work}
Our work has led to several exciting research questions that we aim to address in future work. For example, how might we design multi-agent frameworks for causal inference in cyber-battlespace environments that form a consistent picture across and between agents? Even though the mathematical foundations for
such work have been partially addressed in the literature~\cite{maes2007},
decentralising control is still very much at the research boundary. The problem is complicated
    further by any notions of partial observability, which we do not tackle at all
    in this current work. There is scope to extend the investigation towards an
adversarial multi-agent game, as well as incorporating a training
process based on self-play \cite{digiovanni2021survey}.

There are potential methods to extend our proposed approach. One advantage of the causal rewards
model (over a \gls{nn} rewards model tacked-on to the dynamics model) is that
it is interpretable. 

The great thing about having
interpretable models is that our understanding of this model can be expanded,
perhaps even outside of the observation space of the \gls{rl} agent.

Furtheromre, the concept of counterfactuals from \gls{ci} marries nicely with the related \gls{rl} concept of
regret~\cite{belaire2023regretbased}. Regret, semantically and necessarily,
involves a counterfactual (colloquially, a `what-if' statement). \gls{drl}
systems have been shown to be highly vulnerable to adversarial
noise-based attack. Regret-based learning \cite{regret2} is one of the approaches that could ameliorate this issue in a proactive manner by improving
robustness. Therefore, using counterfactuals to provide resilience to \gls{drl} against adversarial approachs would be an interesting approach.

Finally, as long as
the agent is receiving \textit{some} information from outside its
`environment', the model could augment the intrinsic environment reward
according to extrinsic factors. Applied to the cyber domain, this might allow
the development of agents that only operate on localities of a network but
receive additional information about global network state. Or this could be
more mission driven: agents might be trained to respond to different threats by
taking into account information about the attack using \gls{cia} impact.

\section*{Acknowledgement}
Research funded by Frazer-Nash Consultancy Ltd. on behalf of the Defence Science and Technology Laboratory (Dstl) which is an executive agency of the UK Ministry of Defence providing world class expertise and delivering cutting-edge science and technology for the benefit of the nation and allies. The research supports the Autonomous Resilient Cyber Defence (ARCD) project within the Dstl Cyber Defence Enhancement programme.


\bibliographystyle{elsarticle-num}
\bibliography{References}

\begin{thebibliography}{10}
\expandafter\ifx\csname url\endcsname\relax
  \def\url#1{\texttt{#1}}\fi
\expandafter\ifx\csname urlprefix\endcsname\relax\def\urlprefix{URL }\fi
\expandafter\ifx\csname href\endcsname\relax
  \def\href#1#2{#2} \def\path#1{#1}\fi

\bibitem{sophoswhitepaper}
{Sophos whitepaper},
  \href{https://www.sophos.com/en-us/whitepaper/theimpossible-puzzle-of-cybersecurity}{The
  impossible puzzle of cybersecurity}, {Available at
  \url{https://www.sophos.com/en-us/whitepaper/theimpossible-puzzle-of-cybersecurity}}
  (June 2019).
\newline\urlprefix\url{https://www.sophos.com/en-us/whitepaper/theimpossible-puzzle-of-cybersecurity}

\bibitem{dhir2021prospective}
N.~Dhir, H.~Hoeltgebaum, N.~Adams, M.~Briers, A.~Burke, P.~Jones, Prospective
  artificial intelligence approaches for active cyber defence, arXiv preprint
  arXiv:2104.09981 (2021).

\bibitem{whitehouse2023cyberstrat}
J.~Biden, K.~Harris,
  \href{https://www.whitehouse.gov/wp-content/uploads/2023/03/National-Cybersecurity-Strategy-2023.pdf}{National
  cybersecurity strategy} (2023).
\newline\urlprefix\url{https://www.whitehouse.gov/wp-content/uploads/2023/03/National-Cybersecurity-Strategy-2023.pdf}

\bibitem{friedmann2023cyberai}
L.~Fridman,
  \href{https://lexfridman.com/benjamin-netanyahu-transcript/}{Transcript for
  benjamin netanyahu: Israel, palestine, power, corruption, hate, and peace}
  (2023).
\newline\urlprefix\url{https://lexfridman.com/benjamin-netanyahu-transcript/}

\bibitem{nguyen2021deep}
T.~T. Nguyen, V.~J. Reddi, Deep reinforcement learning for cyber security, IEEE
  Transactions on Neural Networks and Learning Systems (2021).

\bibitem{zhao2020sim}
W.~Zhao, J.~P. Queralta, T.~Westerlund, Sim-to-real transfer in deep
  reinforcement learning for robotics: a survey, in: 2020 IEEE symposium series
  on computational intelligence (SSCI), IEEE, 2020, pp. 737--744.

\bibitem{berkenkamp2017safe}
F.~Berkenkamp, M.~Turchetta, A.~Schoellig, A.~Krause, Safe model-based
  reinforcement learning with stability guarantees, Advances in neural
  information processing systems 30 (2017).

\bibitem{zhang2020cautious}
J.~Zhang, B.~Cheung, C.~Finn, S.~Levine, D.~Jayaraman, Cautious adaptation for
  reinforcement learning in safety-critical settings, in: International
  Conference on Machine Learning, PMLR, 2020, pp. 11055--11065.

\bibitem{liu2022partially}
Q.~Liu, A.~Chung, C.~Szepesv{\'a}ri, C.~Jin, When is partially observable
  reinforcement learning not scary?, in: Conference on Learning Theory, PMLR,
  2022, pp. 5175--5220.

\bibitem{noothigattu2019teaching}
R.~Noothigattu, D.~Bouneffouf, N.~Mattei, R.~Chandra, P.~Madan, K.~R. Varshney,
  M.~Campbell, M.~Singh, F.~Rossi, Teaching ai agents ethical values using
  reinforcement learning and policy orchestration, IBM Journal of Research and
  Development 63~(4/5) (2019) 2--1.

\bibitem{deisenroth2011pilco}
M.~Deisenroth, C.~E. Rasmussen, Pilco: A model-based and data-efficient
  approach to policy search, in: Proceedings of the 28th International
  Conference on machine learning (ICML-11), 2011, pp. 465--472.

\bibitem{Silver2017}
D.~Silver, J.~Schrittwieser, K.~Simonyan, I.~Antonoglou, A.~Huang, A.~Guez,
  T.~Hubert, L.~Baker, M.~Lai, A.~Bolton, Y.~Chen, T.~Lillicrap, F.~Hui,
  L.~Sifre, G.~van~den Driessche, T.~Graepel, D.~Hassabis,
  \href{https://doi.org/10.1038/nature24270}{Mastering the game of go without
  human knowledge}, Nature 550~(7676) (2017) 354--359.
\newblock \href {https://doi.org/10.1038/nature24270}
  {\path{doi:10.1038/nature24270}}.
\newline\urlprefix\url{https://doi.org/10.1038/nature24270}

\bibitem{kaiser2019model}
L.~Kaiser, M.~Babaeizadeh, P.~Milos, B.~Osinski, R.~H. Campbell, K.~Czechowski,
  D.~Erhan, C.~Finn, P.~Kozakowski, S.~Levine, et~al., Model-based
  reinforcement learning for atari, arXiv preprint arXiv:1903.00374 (2019).

\bibitem{pearl2016causal}
J.~Pearl, M.~Glymour, N.~P. Jewell, Causal inference in statistics: A primer,
  John Wiley \& Sons, 2016.

\bibitem{wang2021ordering}
X.~Wang, Y.~Du, S.~Zhu, L.~Ke, Z.~Chen, J.~Hao, J.~Wang, Ordering-based causal
  discovery with reinforcement learning, arXiv preprint arXiv:2105.06631
  (2021).

\bibitem{neuberg2003causality}
L.~G. Neuberg, Causality: models, reasoning, and inference, by judea pearl,
  cambridge university press, 2000, Econometric Theory 19~(4) (2003) 675--685.

\bibitem{glymour2001mind}
C.~N. Glymour, The mind's arrows: Bayes nets and graphical causal models in
  psychology, MIT press, 2001.

\bibitem{sloman2005causal}
S.~Sloman, Causal models: How people think about the world and its
  alternatives, Oxford University Press, 2005.

\bibitem{sharma2017literature}
A.~R. Sharma, P.~Kaushik, Literature survey of statistical, deep and
  reinforcement learning in natural language processing, in: 2017 International
  conference on computing, communication and automation (ICCCA), IEEE, 2017,
  pp. 350--354.

\bibitem{wang2018deep}
W.~Y. Wang, J.~Li, X.~He, Deep reinforcement learning for nlp, in: Proceedings
  of the 56th Annual Meeting of the Association for Computational Linguistics:
  Tutorial Abstracts, 2018, pp. 19--21.

\bibitem{uc2023survey}
V.~Uc-Cetina, N.~Navarro-Guerrero, A.~Martin-Gonzalez, C.~Weber, S.~Wermter,
  Survey on reinforcement learning for language processing, Artificial
  Intelligence Review 56~(2) (2023) 1543--1575.

\bibitem{lin1991programming}
L.-J. Lin, Programming robots using reinforcement learning and teaching, in:
  Proceedings of the ninth National conference on Artificial
  intelligence-Volume 2, 1991, pp. 781--786.

\bibitem{kober2013reinforcement}
J.~Kober, J.~A. Bagnell, J.~Peters, Reinforcement learning in robotics: A
  survey, The International Journal of Robotics Research 32~(11) (2013)
  1238--1274.

\bibitem{kormushev2013reinforcement}
P.~Kormushev, S.~Calinon, D.~G. Caldwell, Reinforcement learning in robotics:
  Applications and real-world challenges, Robotics 2~(3) (2013) 122--148.

\bibitem{afsar2022reinforcement}
M.~M. Afsar, T.~Crump, B.~Far, Reinforcement learning based recommender
  systems: A survey, ACM Computing Surveys 55~(7) (2022) 1--38.

\bibitem{Lin_2023}
Y.~Lin, Y.~Liu, F.~Lin, L.~Zou, P.~Wu, W.~Zeng, H.~Chen, C.~Miao,
  \href{https://doi.org/10.1109%2Ftnnls.2023.3280161}{A survey on reinforcement
  learning for recommender systems}, {IEEE} Transactions on Neural Networks and
  Learning Systems (2023) 1--21\href
  {https://doi.org/10.1109/tnnls.2023.3280161}
  {\path{doi:10.1109/tnnls.2023.3280161}}.
\newline\urlprefix\url{https://doi.org/10.1109%2Ftnnls.2023.3280161}

\bibitem{foley2022autonomous}
M.~Foley, C.~Hicks, K.~Highnam, V.~Mavroudis,
  \href{https://doi.org/10.1145/3488932.3527286}{Autonomous network defence
  using reinforcement learning}, in: Proceedings of the 2022 ACM on Asia
  Conference on Computer and Communications Security, ASIA CCS '22, Association
  for Computing Machinery, New York, NY, USA, 2022, p. 1252–1254.
\newblock \href {https://doi.org/10.1145/3488932.3527286}
  {\path{doi:10.1145/3488932.3527286}}.
\newline\urlprefix\url{https://doi.org/10.1145/3488932.3527286}

\bibitem{foley2023inroads}
M.~Foley, M.~Wang, Z.~M, C.~Hicks, V.~Mavroudis, Inroads into autonomous
  network defence using explained reinforcement learning (2023).
\newblock \href {http://arxiv.org/abs/2306.09318} {\path{arXiv:2306.09318}}.

\bibitem{moerland2023model}
T.~M. Moerland, J.~Broekens, A.~Plaat, C.~M. Jonker, et~al., Model-based
  reinforcement learning: A survey, Foundations and Trends{\textregistered} in
  Machine Learning 16~(1) (2023) 1--118.

\bibitem{luo2022survey}
F.-M. Luo, T.~Xu, H.~Lai, X.-H. Chen, W.~Zhang, Y.~Yu, A survey on model-based
  reinforcement learning (2022).
\newblock \href {http://arxiv.org/abs/2206.09328} {\path{arXiv:2206.09328}}.

\bibitem{polydoros2017survey}
A.~S. Polydoros, L.~Nalpantidis, Survey of model-based reinforcement learning:
  Applications on robotics, Journal of Intelligent \& Robotic Systems 86~(2)
  (2017) 153--173.

\bibitem{martinez2019machine}
J.~Martinez~Torres, C.~Iglesias~Comesa{\~n}a, P.~J. Garcia-Nieto, Machine
  learning techniques applied to cybersecurity, International Journal of
  Machine Learning and Cybernetics 10 (2019) 2823--2836.

\bibitem{han2018reinforcement}
Y.~Han, B.~I. Rubinstein, T.~Abraham, T.~Alpcan, O.~De~Vel, S.~Erfani,
  D.~Hubczenko, C.~Leckie, P.~Montague, Reinforcement learning for autonomous
  defence in software-defined networking, in: Decision and Game Theory for
  Security: 9th International Conference, GameSec 2018, Seattle, WA, USA,
  October 29--31, 2018, Proceedings 9, Springer, 2018, pp. 145--165.

\bibitem{vanhasselt2015deepreinforcementlearningdouble}
H.~van Hasselt, A.~Guez, D.~Silver,
  \href{https://arxiv.org/abs/1509.06461}{Deep reinforcement learning with
  double q-learning} (2015).
\newblock \href {http://arxiv.org/abs/1509.06461} {\path{arXiv:1509.06461}}.
\newline\urlprefix\url{https://arxiv.org/abs/1509.06461}

\bibitem{mnih2016asynchronous}
V.~Mnih, A.~P. Badia, M.~Mirza, A.~Graves, T.~Lillicrap, T.~Harley, D.~Silver,
  K.~Kavukcuoglu, Asynchronous methods for deep reinforcement learning, in:
  International conference on machine learning, PMLR, 2016, pp. 1928--1937.

\bibitem{beechey2023evidential}
M.~Beechey, S.~Lambotharan, K.~G. Kyriakopoulos, Evidential classification for
  defending against adversarial attacks on network traffic, Information Fusion
  92 (2023) 115--126.

\bibitem{pathak2017curiosity}
D.~Pathak, P.~Agrawal, A.~A. Efros, T.~Darrell, Curiosity-driven exploration by
  self-supervised prediction, in: International conference on machine learning,
  PMLR, 2017, pp. 2778--2787.

\bibitem{cage_challenge_announcement}
CAGE Challenge 1, arXiv, 2021.

\bibitem{cyborg}
M.~Standen, M.~Lucas, D.~Bowman, T.~Richer, J.~Kim, D.~Marriott, Cyborg: A gym
  for the development of autonomous cyber agents (08 2021).
\newblock \href {http://arxiv.org/abs/2108.09118} {\path{arXiv:2108.09118}}.

\bibitem{yt}
{Defence Science and Technology Laboratory UK},
  \href{https://github.com/dstl/YAWNING-TITAN}{Yawning titan: An abstract,
  graph based cyber-security simulation environment for autonomous cyber
  operations.} (2023).
\newline\urlprefix\url{https://github.com/dstl/YAWNING-TITAN}

\bibitem{aglietti2021dynamic}
V.~Aglietti, N.~Dhir, J.~González, T.~Damoulas, Dynamic causal bayesian
  optimization (2021).
\newblock \href {http://arxiv.org/abs/2110.13891} {\path{arXiv:2110.13891}}.

\bibitem{yawningtitan}
A.~Andrew, S.~Spillard, J.~Collyer, N.~Dhir, Developing optimal causal
  cyber-defence agents via cyber security simulation, in: Workshop on Machine
  Learning for Cybersecurity (ML4Cyber), 2022.

\bibitem{pa}
{Defence Science and Technology Laboratory UK},
  \href{https://github.com/Autonomous-Resilient-Cyber-Defence/PrimAITE}{Primary-level
  ai training environment ({PrimAITE})} (2023).
\newline\urlprefix\url{https://github.com/Autonomous-Resilient-Cyber-Defence/PrimAITE}

\bibitem{cygil}
L.~Li, R.~Fayad, A.~Taylor, Cygil: A cyber gym for training autonomous agents
  over emulated network systems, arXiv preprint arXiv:2109.03331 (2021).

\bibitem{farland}
A.~Molina-Markham, C.~Miniter, B.~Powell, A.~Ridley, Network environment design
  for autonomous cyberdefense, arXiv preprint arXiv:2103.07583 (2021).

\bibitem{mssim}
{Microsoft Defender Research Team},
  \href{https://www.microsoft.com/en-us/research/project/cyberbattlesim/}{Cyberbattlesim},
  available at
  \url{https://www.microsoft.com/en-us/research/project/cyberbattlesim/}
  (2021).
\newline\urlprefix\url{https://www.microsoft.com/en-us/research/project/cyberbattlesim/}

\bibitem{rigaki2023out}
M.~Rigaki, O.~Luk{\'a}{\v{s}}, C.~A. Catania, S.~Garcia, Out of the cage: How
  stochastic parrots win in cyber security environments, arXiv preprint
  arXiv:2308.12086 (2023).

\bibitem{towers_gymnasium_2023}
M.~Towers, J.~K. Terry, A.~Kwiatkowski, J.~U. Balis, G.~d. Cola, T.~Deleu,
  M.~Goulão, A.~Kallinteris, A.~KG, M.~Krimmel, R.~Perez-Vicente, A.~Pierré,
  S.~Schulhoff, J.~J. Tai, A.~T.~J. Shen, O.~G. Younis,
  \href{https://zenodo.org/record/8127025}{Gymnasium} (Mar. 2023).
\newblock \href {https://doi.org/10.5281/zenodo.8127026}
  {\path{doi:10.5281/zenodo.8127026}}.
\newline\urlprefix\url{https://zenodo.org/record/8127025}

\bibitem{vyas2023automated}
S.~Vyas, J.~Hannay, A.~Bolton, P.~P. Burnap, Automated cyber defence: A review
  (2023).
\newblock \href {http://arxiv.org/abs/2303.04926} {\path{arXiv:2303.04926}}.

\bibitem{nyberg2023training}
J.~Nyberg, P.~Johnson, Training automated defense strategies using graph-based
  cyber attack simulations, arXiv preprint arXiv:2304.11084 (2023).

\bibitem{collyer2022acd}
J.~Collyer, A.~Andrew, D.~Hodges, Acd-g: Enhancing autonomous cyber defense
  agent generalization through graph embedded network representation,
  International Conference on Machine Learning, 2022.

\bibitem{sutton2018reinforcement}
R.~S. Sutton, A.~G. Barto, Reinforcement learning: An introduction, MIT press,
  2018.

\bibitem{forrester1971counterintuitive}
J.~W. Forrester, Counterintuitive behavior of social systems, Theory and
  decision 2~(2) (1971) 109--140.

\bibitem{hernan2010causal}
M.~A. Hern{\'a}n, J.~M. Robins, Causal inference (2010).

\bibitem{10.1145/122344.122377}
R.~S. Sutton, \href{https://doi.org/10.1145/122344.122377}{Dyna, an integrated
  architecture for learning, planning, and reacting}, SIGART Bull. 2~(4) (1991)
  160–163.
\newblock \href {https://doi.org/10.1145/122344.122377}
  {\path{doi:10.1145/122344.122377}}.
\newline\urlprefix\url{https://doi.org/10.1145/122344.122377}

\bibitem{janner2021trust}
M.~Janner, J.~Fu, M.~Zhang, S.~Levine, When to trust your model: Model-based
  policy optimization (2021).
\newblock \href {http://arxiv.org/abs/1906.08253} {\path{arXiv:1906.08253}}.

\bibitem{manadhata2004measuring}
P.~Manadhata, J.~M. Wing, Measuring a system's attack surface, School of
  Computer Science, Carnegie Mellon University Pittsburgh, PA, USA, 2004.

\bibitem{scikitlearn}
F.~Pedregosa, G.~Varoquaux, A.~Gramfort, V.~Michel, B.~Thirion, O.~Grisel,
  M.~Blondel, P.~Prettenhofer, R.~Weiss, V.~Dubourg, J.~Vanderplas, A.~Passos,
  D.~Cournapeau, M.~Brucher, M.~Perrot, E.~Duchesnay, Scikit-learn: Machine
  learning in python, Journal of Machine Learning Research 12 (2011)
  2825--2830.

\bibitem{dowhy}
A.~Sharma, E.~Kiciman, et~al., Dowhy: {A Python package for causal inference},
  https://github.com/microsoft/dowhy (2019).

\bibitem{Pineda2021MBRL}
L.~Pineda, B.~Amos, A.~Zhang, N.~O. Lambert, R.~Calandra,
  \href{https://arxiv.org/abs/2104.10159}{Mbrl-lib: A modular library for
  model-based reinforcement learning}, Arxiv (2021).
\newline\urlprefix\url{https://arxiv.org/abs/2104.10159}

\bibitem{stable-baselines3}
A.~Raffin, A.~Hill, A.~Gleave, A.~Kanervisto, M.~Ernestus, N.~Dormann,
  \href{http://jmlr.org/papers/v22/20-1364.html}{Stable-baselines3: Reliable
  reinforcement learning implementations}, Journal of Machine Learning Research
  22~(268) (2021) 1--8.
\newline\urlprefix\url{http://jmlr.org/papers/v22/20-1364.html}

\bibitem{tensorflow2015whitepaper}
M.~Abadi, A.~Agarwal, P.~Barham, E.~Brevdo, Z.~Chen, C.~Citro, G.~S.Corrado,
  A.~Davis, J.~Dean, M.~Devin, S.~Ghemawat, I.~Goodfellow, A.~Harp, G.~Irving,
  M.~Isard, Y.~Jia, R.~Jozefowicz, L.~Kaiser, M.~Kudlur, J.~Levenberg,
  D.~Man\'{e}, R.~Monga, S.~Moore, D.~Murray, C.~Olah, M.~Schuster, J.~Shlens,
  B.~Steiner, I.~Sutskever, K.~Talwar, P.~Tucker, V.~Vanhoucke, V.~Vasudevan,
  F.~Vi\'{e}gas, O.~Vinyals, P.~Warden, M.~Wattenberg, M.~Wicke, Y.~Yu,
  X.~Zheng, \href{https://www.tensorflow.org/}{{TensorFlow}: Large-scale
  machine learning on heterogeneous systems}, software available from
  tensorflow.org (2015).
\newline\urlprefix\url{https://www.tensorflow.org/}

\bibitem{paszke2017automatic}
A.~Paszke, S.~Gross, S.~Chintala, G.~Chanan, E.~Yang, Z.~DeVito, Z.~Lin,
  A.~Desmaison, L.~Antiga, A.~Lerer, Automatic differentiation in pytorch, in:
  NIPS-W, 2017.

\bibitem{cuda}
D.~Luebke, Cuda: Scalable parallel programming for high-performance scientific
  computing, in: 2008 5th IEEE International Symposium on Biomedical Imaging:
  From Nano to Macro, 2008, pp. 836--838.
\newblock \href {https://doi.org/10.1109/ISBI.2008.4541126}
  {\path{doi:10.1109/ISBI.2008.4541126}}.

\bibitem{arcd}
{Frazer-Nash Consultancy}, \href{https://www.fnc.co.uk/arcd/}{Autonomous
  resilient cyber defence}, available on January 2024 at
  https://www.fnc.co.uk/arcd/.
\newline\urlprefix\url{https://www.fnc.co.uk/arcd/}

\bibitem{maes2007}
S.~Maes, S.~Meganck, B.~Manderick,
  \href{https://www.sciencedirect.com/science/article/pii/S0888613X06001253}{Inference
  in multi-agent causal models}, International Journal of Approximate Reasoning
  46~(2) (2007) 274--299, special Track on Uncertain Reasoning of the 18th
  International Florida Artificial Intelligence Research Symposium (FLAIRS
  2005).
\newblock \href {https://doi.org/https://doi.org/10.1016/j.ijar.2006.09.005}
  {\path{doi:https://doi.org/10.1016/j.ijar.2006.09.005}}.
\newline\urlprefix\url{https://www.sciencedirect.com/science/article/pii/S0888613X06001253}

\bibitem{digiovanni2021survey}
A.~DiGiovanni, E.~C. Zell, Survey of self-play in reinforcement learning, arXiv
  preprint arXiv:2107.02850 (2021).

\bibitem{belaire2023regretbased}
R.~Belaire, P.~Varakantham, D.~Lo, Regret-based optimization for robust
  reinforcement learning (2023).
\newblock \href {http://arxiv.org/abs/2302.06912} {\path{arXiv:2302.06912}}.

\bibitem{regret2}
R.~Belaire, P.~Varakantham, D.~Lo, Robust deep reinforcement learning through
  regret neighborhoods, available at https://doi.org/10.48550/arXiv.2302.06912
  (02 2023).

\end{thebibliography}





\end{document}